\PassOptionsToPackage{table}{xcolor}
\documentclass{antgroup}

\ifdefined\XeTeXrevision
  \usepackage[OT1]{fontenc}
\fi
\PassOptionsToPackage{numbers, compress}{natbib}
\usepackage{antgroup}
\usepackage{graphicx}
\graphicspath{{images/}}
\usepackage{xcolor}
\usepackage{tikz}
\usepackage{todonotes}
\usepackage{multirow}
\usepackage{amsmath}
\usepackage{cleveref}
\usepackage{subcaption}
\usepackage{multicol}
\usepackage{amssymb}
\usepackage{array}
\usepackage{bm}
\usepackage{enumitem}
\usepackage{algorithm}
\usepackage{algorithmic}
\usepackage{tabularx}
\usepackage{longtable}
\usepackage{makecell}
\usepackage{booktabs}
\definecolor{OurModelRow}{HTML}{EBEBFF}
\usepackage{amsthm}
\usepackage[most]{tcolorbox}
\usepackage{mathtools}
\usepackage{amsfonts}
\usepackage{pifont} %
\usepackage{tablefootnote}
\usepackage[normalem]{ulem}
\useunder{\uline}{\ul}{}

\theoremstyle{plain}

\theoremstyle{definition}

\theoremstyle{remark}

\renewcommand\thefootnote{}

\definecolor{singvltitlenavy}{HTML}{102D57}
\newcommand{\papertitlelogo}{\raisebox{-0.16em}{\includegraphics[height=1.20em]{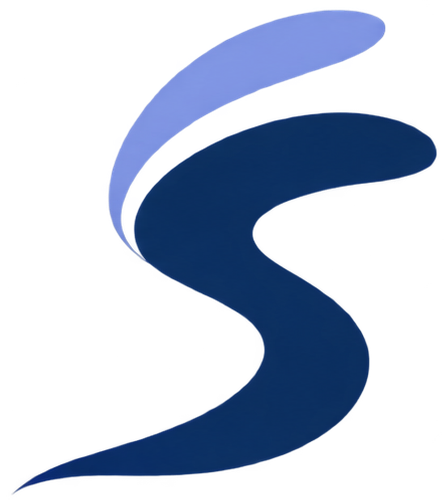}}}
\title{\papertitlelogo\kern-0.04em ingVL-\textcolor{singvltitlenavy}{S}1: Unified Multimodal Decision Models with Efficient Shared-Prefix Parallel Inference}
\author{{\fontsize{12}{14}\selectfont SingVL Team}}
\affiliation{Ant Group}

\begin{document}
\maketitle

\begin{tcolorbox}[
  colback=blue!5!white,
  colframe=blue!15!white,
  boxrule=0.4pt,
  arc=2mm,
  left=2mm,
  right=2mm,
  top=2mm,
  bottom=2mm
]
\begin{abstract}
While large multimodal models excel at open-ended generation and reasoning, using them for frequent structured decision making remains inefficient due to autoregressive decoding. Building a unified multimodal decision model faces two core challenges: balancing the trade-off between bidirectional decision accuracy and shared-prefix efficiency across multiple questions, and developing effective training recipes to unify strong text reasoning and visual understanding into a single model. We introduce \textbf{SingVL-S1}, a family of open-source 4B and 27B multimodal decision models that unify \emph{Choice}, \emph{Noul}, and \emph{Score} as single-token prediction. To train these models, we curate over 9.2M text and 5.5M multimodal examples and incorporate recursive data improvement for iterative data refinement. We then adopt a \emph{sample-train-merge} paradigm with two-stage attention training and expert merging to integrate text and vision strengths into a unified model. At inference time, SingVL-S1 uses full bidirectional attention for single-question accuracy and switches to RI-Mask parallel execution with logical position alignment and per-branch state isolation to answer multiple shared-prefix questions in one forward pass. SingVL-S1 4B achieves state-of-the-art Decision Index Full scores of \textbf{59.35} on Text and \textbf{71.18} on Vision, surpassing the strongest 4B Vision baseline by 3.3 points, and ranks first across five external public benchmarks with a \textbf{78.47} overall average. On a single accelerator with a 10,000-token context and ten questions, RI-Mask reduces median local API latency from 2,452.4\,ms to \textbf{1,061.1\,ms}, delivering a \textbf{2.31$\times$} speedup over prefix-cached batching and a \textbf{9.13$\times$} speedup over serial inference.
\end{abstract}
{\centering
\begin{minipage}{0.85\linewidth}
  \centering
  \refstepcounter{figure}
  \label{fig:performance-radar}
  \includegraphics[width=\linewidth]{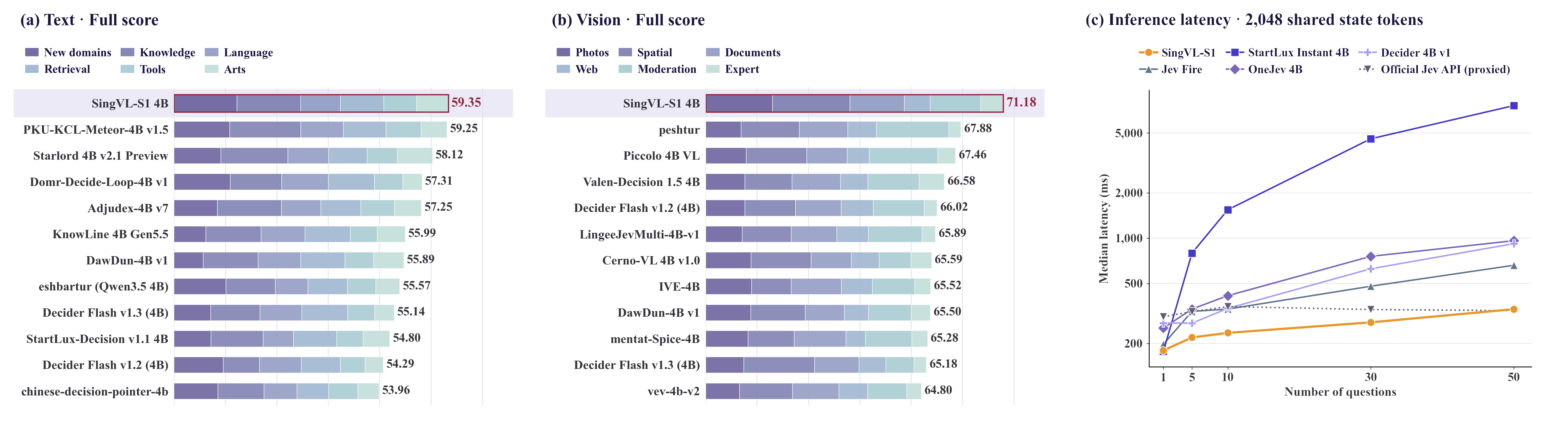}
\end{minipage}\par}
\begin{quote}
\href{https://huggingface.co/inclusionAI/SingVL_S1_4B}{%
  \raisebox{-0.25em}{\includegraphics[height=1.4em]{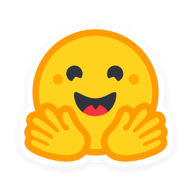}}%
}\enspace\textbf{Hugging Face Model:} \url{https://huggingface.co/inclusionAI/SingVL_S1_4B}
\par
\href{https://huggingface.co/inclusionAI/SingVL_S1_27B}{%
  \raisebox{-0.25em}{\includegraphics[height=1.4em]{huggingface-logo.png}}%
}\enspace\textbf{Hugging Face Model:} \url{https://huggingface.co/inclusionAI/SingVL_S1_27B}
\end{quote}
\end{tcolorbox} 

\section{Introduction}

As large language and multimodal models move beyond chat assistants into production agents and interactive systems, their speed and reliability increasingly hinge on frequent, structured decisions. Across workflows such as tool calling, content moderation, and computer use, a system must continually route requests, validate actions, inspect interface states, or score candidate outputs under tight latency budgets. While instruction-tuned generative models remain essential for open-ended reasoning and text generation, prompting them to generate multi-token text responses for these bounded decisions is inefficient and requires fragile output parsing. System-1 decision models, exemplified by Jev~\citep{typesafe2026jev114}, provide a complementary alternative: given an input context, a question, and a set of candidate options, they predict a probability distribution over discrete choices, binary judgments, or ordinal scores in a single forward pass. Avoiding multi-token generation cuts latency, while the predicted probabilities allow downstream systems to act immediately on high-confidence cases and escalate uncertain ones to generative models.

Despite rapid progress~\citep{dhankhar2026foundationdecisionmodelsdrex,baseten2026mammoth,zhu2026interndecisionefficientmultimodaldecision}, building general-purpose multimodal decision models raises two practical challenges. First, real applications often ask several independent questions about the same long document, interaction history, or image. Full bidirectional attention improves accuracy over causal attention because evidence and candidates can attend to each other, but it makes the evidence representation depend on the question and prevents reuse across questions. Causal attention allows prefix caching, but lowers decision accuracy. Second, strong performance across both text reasoning and visual tasks, including perception, document and chart reading, and GUI interaction, requires broad cross-modal data and effective ways to combine text and visual strengths.

We introduce \textbf{SingVL-S1}, a family of 4B and 27B multimodal decision models built to address both challenges (Figure~\ref{fig:overview}). Using hybrid backbones that interleave Full Attention and Gated DeltaNet (GDN) layers, SingVL-S1 unifies classification (\emph{Choice}), proposition verification (\emph{Noul}), and ordinal rating (\emph{Score})~\citep{typesafe2026primitives} as single-position probability prediction over up to 256 single-token candidate codes through the native language-modeling head. To combine bidirectional accuracy with shared-evidence reuse, we apply \textbf{block-bidirectional attention} in Full Attention layers: the shared evidence prefix and each question block are internally bidirectional, and each question attends to the full prefix, while the prefix attends only to itself. At inference time, \textbf{RI-Mask}~\citep{singguard2026,singvl2026} packs multiple independent questions over the same text or visual input into one forward pass, using cross-layer question isolation, logical position alignment, and separate GDN states per branch. We convert more than 9M text examples from over 900 sources and more than 5M curated multimodal records into a unified System-1 format. To further improve the data quality, we also incorporate a recursive data improvement process to synthesize and iteratively refine the training data.

We evaluate SingVL-S1 across public leaderboards, controlled ablations, and local inference latency tests. SingVL-S1 4B achieves \textbf{\textit{state-of-the-art}} Decision Index Full scores of \textbf{59.35} on Text and \textbf{71.18} on Vision, and ranks \textbf{\textit{first}} on every aggregate metric across five external public benchmarks covering text judgment and visual grounding. On the efficiency side, block-bidirectional attention preserves most of the accuracy gain of full bidirectional attention while enabling RI-Mask to accelerate ten-question inference over a 10,000-token context by $2.31\times$ over prefix-cached batching on a single accelerator. Our main contributions are summarized as follows:
\begin{itemize}
  \item \textbf{Unified Multimodal Decision Model Family.} We release SingVL-S1 in 4B and 27B sizes, unifying Choice, Noul, and Score decisions with single-position native-head readout; SingVL-S1 4B ranks first on both Text Full and Vision Full among matched 4B-class models on Decision Index.
  \item \textbf{Shared-Prefix Parallel Inference with Block-Bidirectional Attention.} We combine question-independent block-bidirectional encoding with RI-Mask, M-RoPE~\citep{wang2024qwen2vl} alignment, and per-branch GDN state isolation to answer multiple independent questions over shared multimodal evidence in one forward pass, achieving a $2.31\times$ speedup over prefix-cached batching while keeping most of the accuracy gain of full bidirectional attention.
  \item \textbf{Empirical Architecture Design and Training Recipe.} We present an end-to-end training pipeline that combines modality expert training and recursive data improvement to train a unified multimodal decision model. Beyond releasing the models, we analyze key architectural and training choices through ablation studies on backbones, readout heads, attention masks, data scale, merging strategies, prompt templates, and layer repetition.
\end{itemize}

\section{Data Construction} 
We collect multimodal and text data from two complementary sources to train decision models. We derive decision examples from general-purpose datasets for classification, question answering, retrieval, reasoning, preference comparison, and graphical user interface (GUI) interaction. We also use datasets developed for decision models, including Open-Jev-v1.1~\citep{cai2026openjev11} and the product-relevance subset of LemonDecider-Decision-Mix~\citep{inclusionai2026lemonmix,reddy2022shoppingqueries}.

\begin{figure}[!htbp]
  \centering
  \includegraphics[width=.325\linewidth]{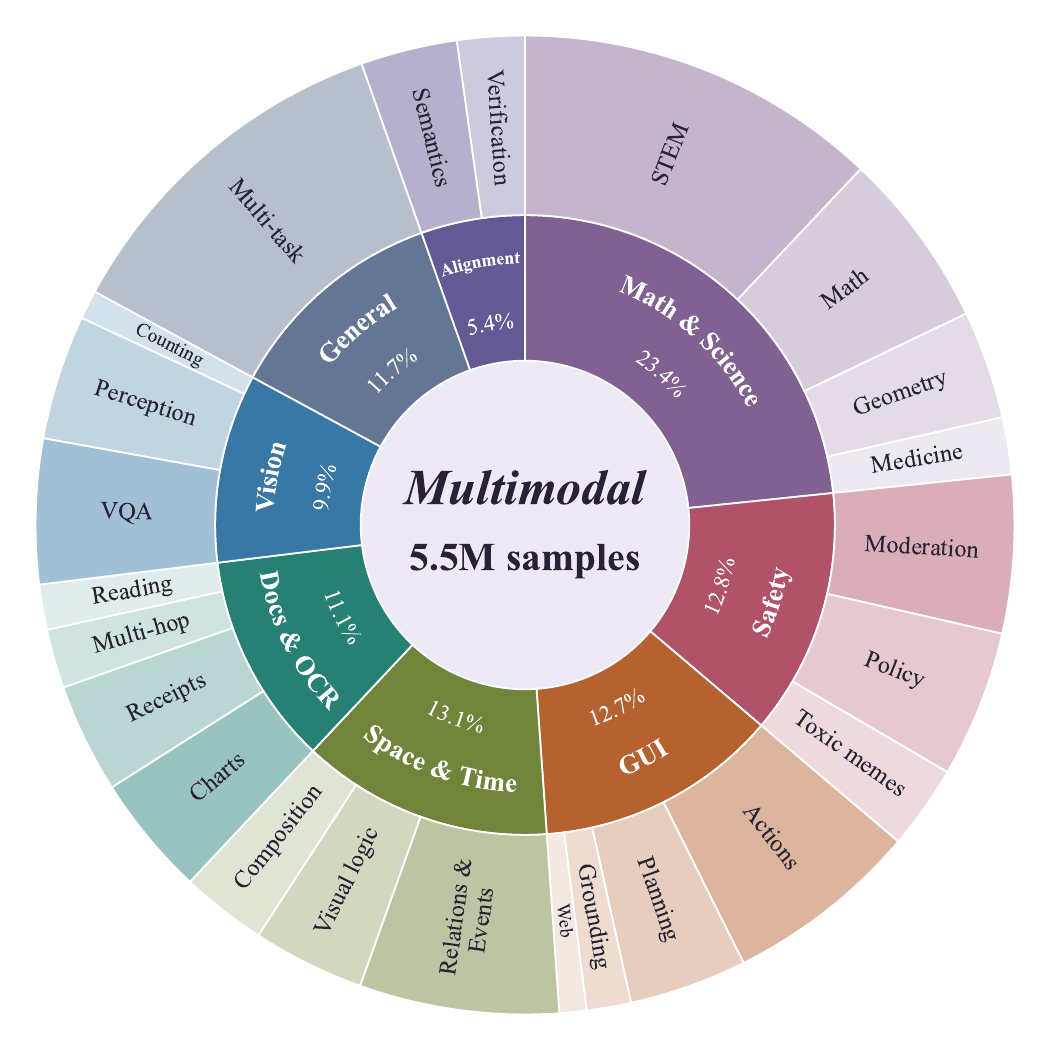}\hfill
  \makebox[.325\linewidth]{\raisebox{.004\linewidth}{\includegraphics[width=.317\linewidth]{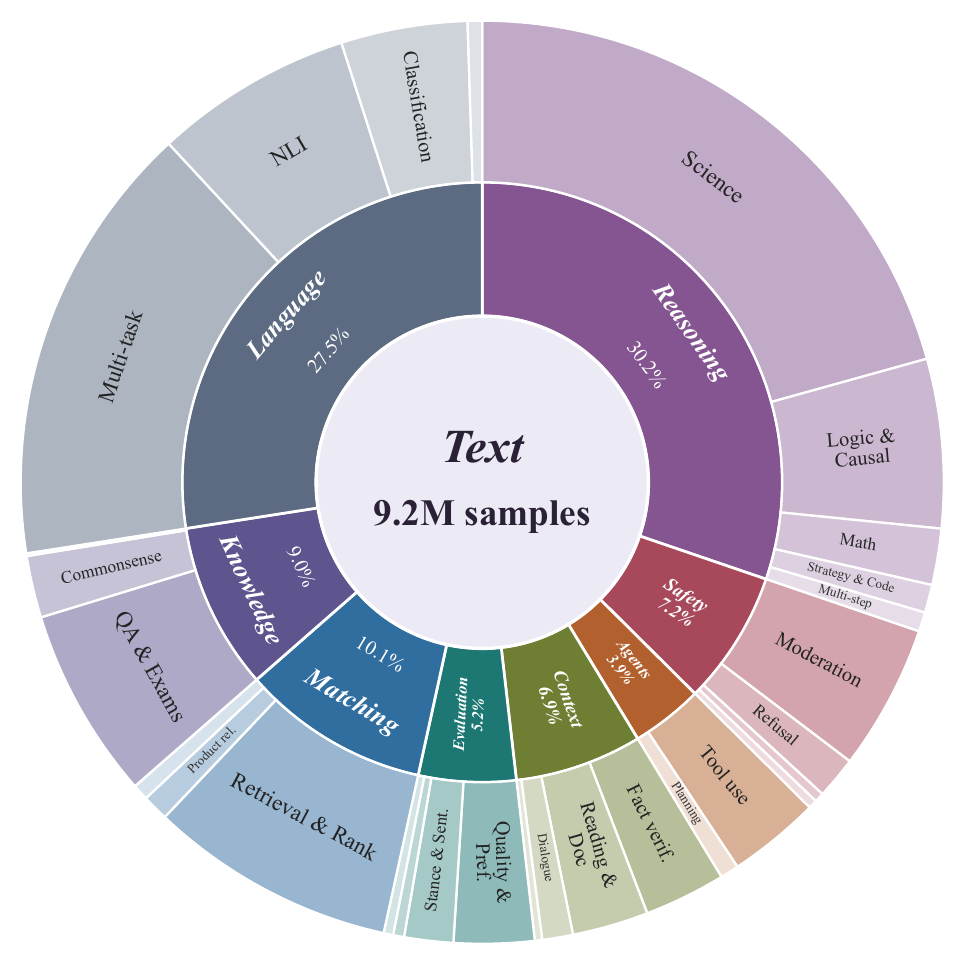}}}\hfill
  \includegraphics[width=.325\linewidth]{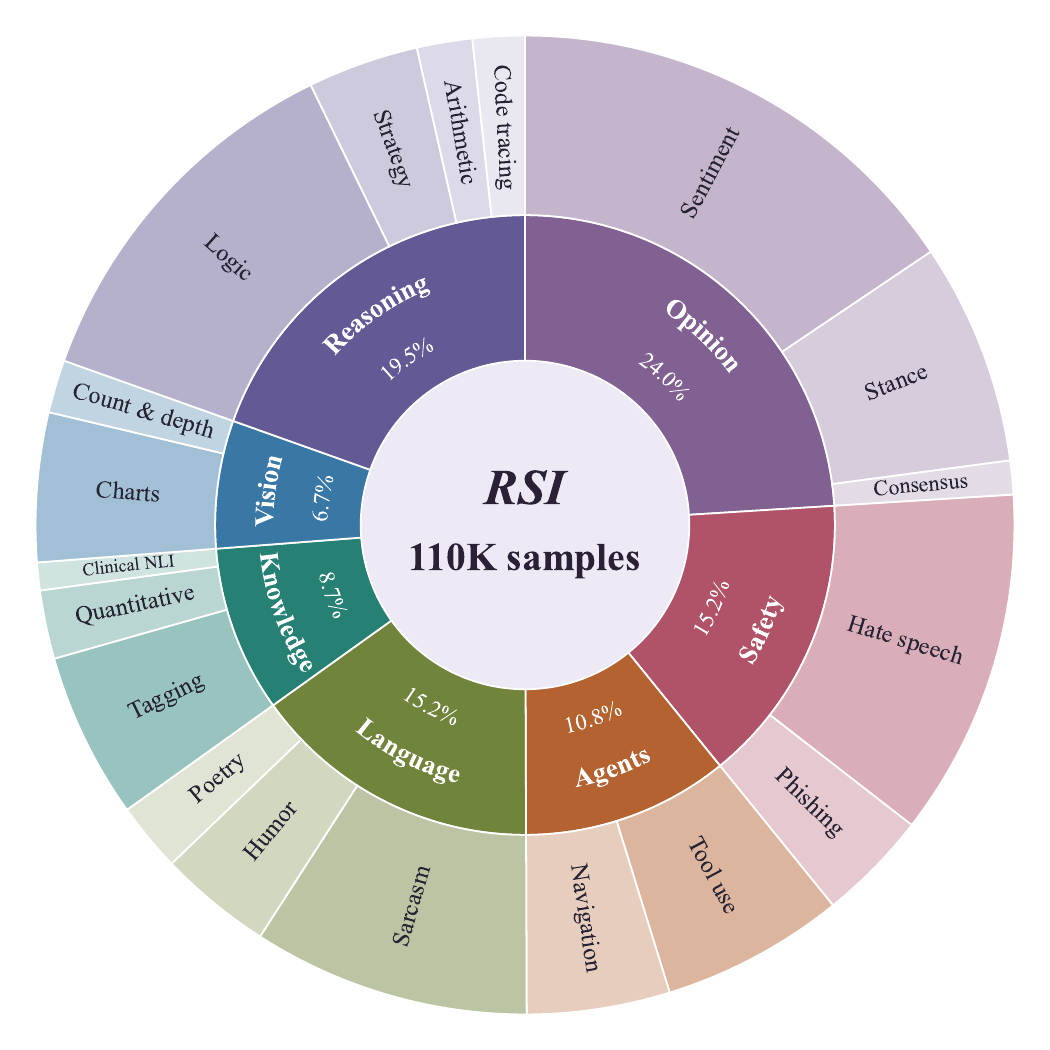}
  \caption{\textbf{Training data distribution.} From left to right, the panels cover (a) multimodal data, (b) text data, and (c) targeted data for recursive improvement (RSI). The inner ring shows the share of examples in each domain, and the outer ring breaks each domain down by capability.}
  \label{fig:training-data-distribution}
\end{figure}

We organize the multimodal and text collections using separate capability taxonomies to reflect the tasks in each modality. We then convert both collections into the unified decision format described in Section~\ref{sec:decision-example-construction}. Figure~\ref{fig:training-data-distribution} summarizes the distribution of training samples by domain.

\subsection{Data Distribution}

\subsubsection{Multimodal Data}
We curate approximately 5.5 million multimodal training samples spanning natural images, scientific diagrams, charts, documents, interface screenshots, multi-image inputs, and videos. We group the samples into eight domains based on the primary tasks of their sources.

\begin{itemize}[leftmargin=1.1em,labelsep=0.5em]
  \item \textbf{Visual perception and understanding.} Visual perception (9.9\%) covers object recognition, fine-grained attribute identification, counting, and visual question answering. Document understanding and optical character recognition (11.1\%) include text extraction, chart interpretation, and multi-hop reasoning over structured visual content. Vision--language alignment (5.4\%) involves matching images to descriptions, interpreting their joint meaning, and verifying textual claims against visual evidence.
  \item \textbf{Multimodal reasoning.} Mathematics and science form the largest domain (23.4\%), with tasks ranging from solving geometry problems to interpreting scientific diagrams and medical images. Spatial and temporal reasoning (13.1\%) covers spatial relations, visual logic, compositional reasoning, and the ordering of events across video frames.
  \item \textbf{Interactive and application-oriented decisions.} GUI tasks (12.7\%) require the model to locate interface elements, select actions, and plan steps to complete tasks on websites and in applications. Safety and compliance tasks (12.8\%) require the model to identify harmful content and determine whether images and accompanying text violate explicit policies.
\end{itemize}

\subsubsection{Text Data}
We construct a text-only corpus of approximately 9.2 million decision examples from over 900 distinct sources, combining general-purpose language datasets with decision-oriented supplements such as LemonDecider-Decision-Mix~\citep{inclusionai2026lemonmix}. Figure~\ref{fig:training-data-distribution}(b) reports the distribution across eight primary domains, reflecting a task mix centered on reasoning and language understanding while covering retrieval, evaluation, safety, and agentic decisions.

\begin{itemize}[leftmargin=1.1em,labelsep=0.5em]
  \item \textbf{Reasoning and knowledge.} Reasoning is the largest domain (30.2\%), covering scientific, mathematical, logical--causal, strategy, program, and multi-step reasoning. Knowledge (9.0\%) complements these tasks with multi-subject exams, commonsense, and domain-specific question answering.
  \item \textbf{Language and context.} Language (27.5\%) comprises general multitask understanding, natural language inference, fine-grained classification, and multilabel decisions. Context (6.9\%) focuses on fact verification, long-passage reading comprehension, multi-turn dialogue state tracking, and structured document inference.
  \item \textbf{Matching, safety, evaluation, and agents.} Matching (10.1\%) covers query--document relevance, hard-negative reranking, product relevance, and tool retrieval. Safety (7.2\%) includes content moderation, refusal boundaries, phishing detection, and rule following. Evaluation (5.2\%) spans preference comparison, stance and sentiment analysis, factuality, and style judgment, and agents (3.9\%) cover tool use, instruction following, and planning.
\end{itemize}

\textbf{Curation and decontamination.}
We apply three balancing and hygiene steps prior to format conversion. First, we cap high-volume general sources and downsample over-represented scenario-specific rule data so that no single source dominates the training mixture. Second, we exclude confirmed benchmark-overlap items along with their shared-material case groups. Third, we hold out official development splits from training and retain them solely for evaluation.



\subsection{Recursive Data Improvement}

\begin{figure}[htbp]
  \centering
  \includegraphics[width=\linewidth]{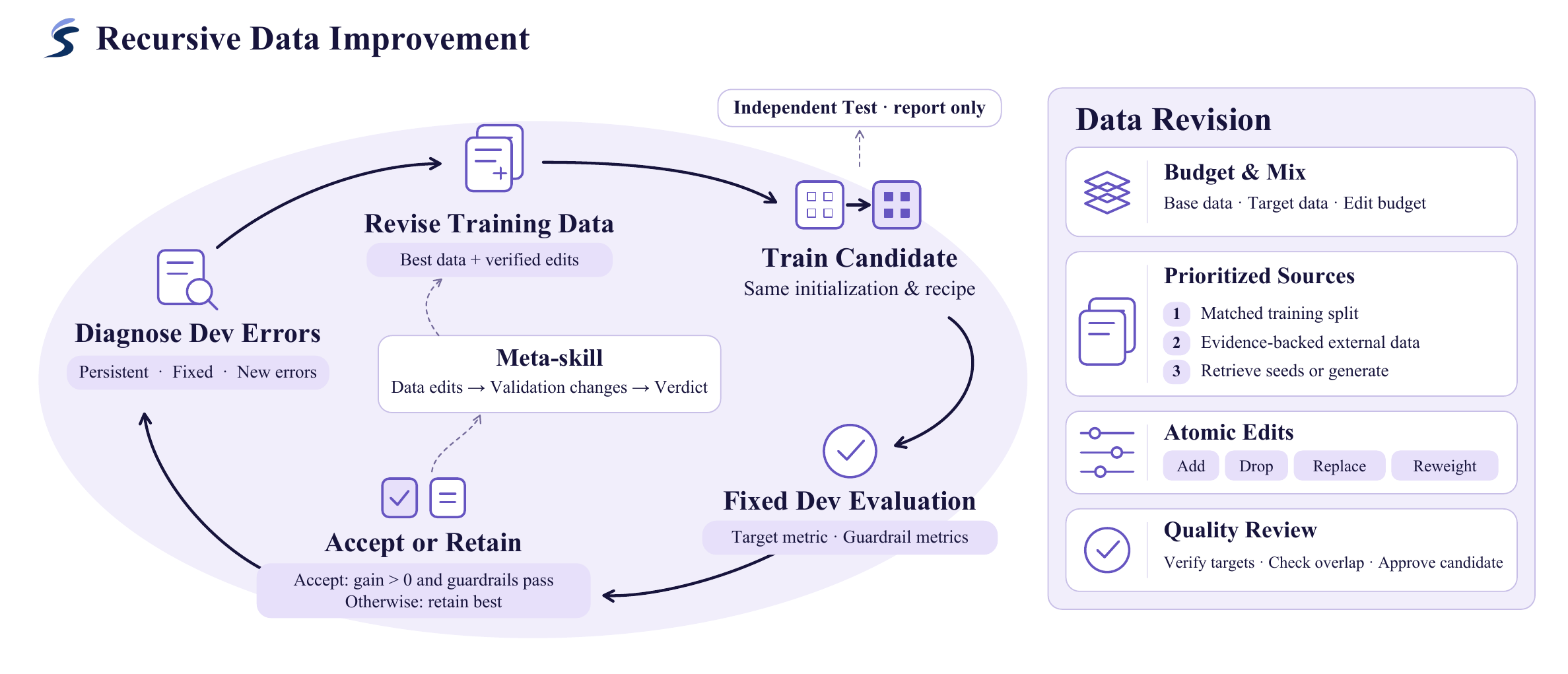}
  \caption{\textbf{Recursive data improvement.} Each round diagnoses errors on a fixed development set, revises the target data under bounded budgets and quality checks, and retrains from the same initialization. Verified gains update the best dataset, independent test sets remain report-only, and distilled meta-skills guide later rounds.}
  \label{fig:recursive-data-improvement}
\end{figure}

Large-scale general data provides broad coverage across modalities and domains, but a one-pass collection leaves room to further improve data quality, coverage, and composition. Our recursive data improvement loop turns data construction into an iterative process, using feedback from a fixed development set to refine a targeted training subset over multiple rounds. As shown in Figure~\ref{fig:recursive-data-improvement}, each round diagnoses where the current model falls short, updates the subset, and retrains from the same initial weights.

\textbf{Error diagnosis and data revision.}
At the start of each round, predictions on the development set are compared with the current best model to identify persistent errors, newly fixed cases, and regressions. Based on these observations, each round selects the priority capability gaps to target. Data sourcing then starts from matched training splits and relevant external datasets. When coverage is still limited, new examples are retrieved from similar seeds or synthesized from new contexts. Under a fixed per-round budget, the target subset is updated by adding examples, removing noisy ones, replacing weak items, or reweighting existing groups. All candidates are checked for format correctness and label or rule consistency before training.

\textbf{Evaluation and reflection.}
Each revised target subset is combined with a fixed general-purpose corpus and trained from the same initial checkpoint and training recipe. If a revision improves development-set performance without hurting protected capabilities, it becomes the new best dataset for the next round. Otherwise, the loop keeps the previous best dataset. In either case, the outcomes are recorded as meta-skills to guide data sourcing, composition, and editing in later rounds.

\paragraph{Data distribution.}
The RSI collection contains approximately 110K training examples, including roughly 84K text-only examples and 25K image--text pairs. We built this collection through a combination of manual curation and automated revision. Figure~\ref{fig:training-data-distribution}(c) groups the 19 capabilities into seven domains. Opinion analysis accounts for the largest share (24.0\%) and covers sentiment, stance, and consensus. Reasoning (19.5\%) includes logical deduction, strategy, arithmetic, and code tracing. The remaining examples cover language (15.2\%), safety (15.2\%), agent tasks (10.8\%), knowledge (8.7\%), and vision (6.7\%).

\subsection{Decision Format Conversion}
\label{sec:decision-example-construction}
\begin{figure}[htbp]
  \centering
  \includegraphics[width=\linewidth]{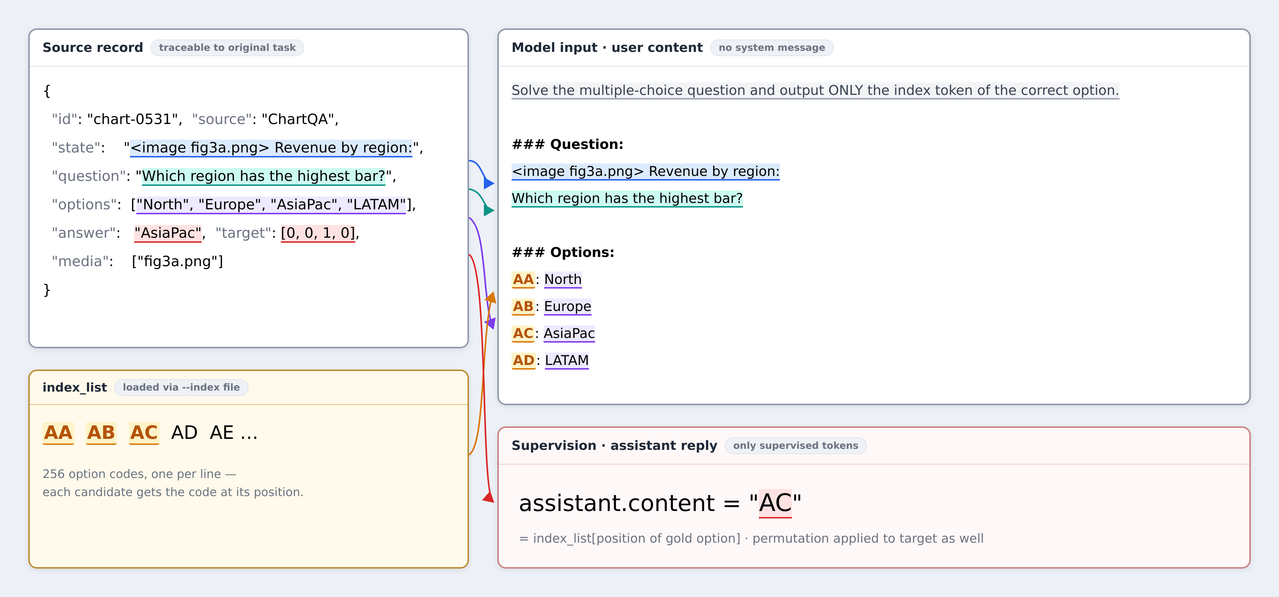}\hfill
  \caption{\textbf{Overview of the decision data format and conversion pipeline.} The source record~\citep{masry2022chartqa} is mapped into a unified multiple-choice conversation using a predefined template and two-letter index codes (e.g., AA, AB).}
  \label{fig:decision-data-format}
\end{figure}

\textbf{Unified decision data scheme.} As shown in Figure~\ref{fig:decision-data-format}, a decision example defines a probability distribution over a finite set of candidates for a question and its evidence. The \texttt{state} field holds shared text or images, \texttt{question} gives the instruction, \texttt{options} gives the candidates, \texttt{answer} records the answer, and \texttt{target} stores the supervision signal in candidate order. We retain the sample identifier, source, original instruction, and media references so that each converted example can be traced to its original task.

\begin{itemize}
  \item \textbf{Existing candidates.} Keep the original candidate meanings and correct option. Natural language inference becomes a Choice task with entailment, neutrality, and contradiction as mutually exclusive options. Any permutation of the options is applied to the target as well.
  \item \textbf{Existing labels or ratings.} Convert each independently applicable label in a multilabel task into a separate Noul question. Preserve the original scale for ordinal ratings. Preserve exact match, substitute, complement, and irrelevant as the four choices in product relevance.
  \item \textbf{Reference answers or verifiable rules.} Construct plausible distractors for open-ended question answering, mathematics, or program reasoning and verify all candidates against the original evidence or executable rules. For program-output prediction, check the type, value, and uniqueness of the correct candidate.
  \item \textbf{Visual evidence.} Preserve image order, references in the question, and region identifiers. For chart questions, verify that numerical tolerances do not make several candidates equivalent. When converting free-form localization into selection among candidate boxes, record it as a derived task.
\end{itemize}

\section{Method}

\begin{figure}[!t]
  \centering
  \includegraphics[width=\linewidth]{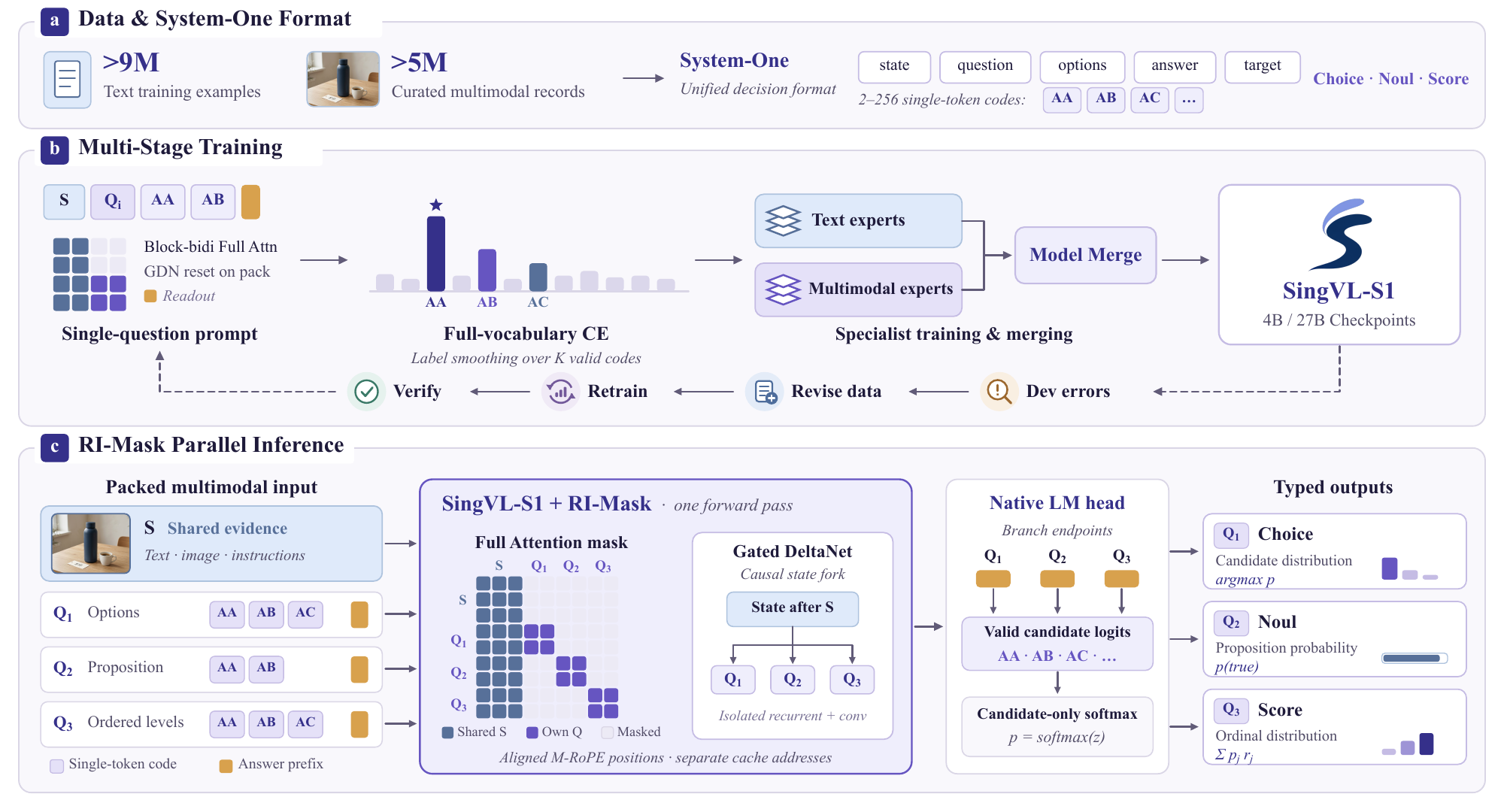}
  \caption{\textbf{SingVL-S1 data construction, multi-stage training, and RI-Mask inference.}
  (a) System-1 converts text and multimodal records into a common format for Choice, Noul, and Score.
  (b) Text and multimodal experts are trained to predict candidate codes at the answer position using full-vocabulary cross-entropy, then merged within each model scale.
  (c) RI-Mask reuses a shared evidence prefix across isolated question branches in one forward pass. The native language model head scores each branch at its final position and normalizes over its valid candidates.}
  \label{fig:overview}
\end{figure}

This section presents the design of SingVL-S1, as summarized in Figure~\ref{fig:overview}. We first describe the hybrid backbone, block-bidirectional attention, and native-head readout in Section~\ref{sec:method-architecture}, then detail our training objective and expert merging pipeline in Section~\ref{sec:method-training}, and finally introduce the inference template and RI-Mask parallel execution mechanism in Section~\ref{sec:method-inference}.

\subsection{Architecture}
\label{sec:method-architecture}
We build SingVL-S1 on a multimodal backbone and adapt it for single-token decisions and prefix reuse. Below, we describe the backbone, the attention mask that keeps shared evidence independent of individual questions, and the readout head used to score candidates.

\textbf{Backbone.}
SingVL-S1 uses ZwZ2 models~\citep{wei2026zooming} as its backbones. Both the SingVL-S1-4B and SingVL-S1-27B variants interleave Full Attention layers with Gated DeltaNet (GDN) layers: Full Attention layers support bidirectional interaction across tokens, while GDN layers retain causal recurrence.

\begin{figure}[!htbp]
  \centering
  \includegraphics[width=\linewidth]{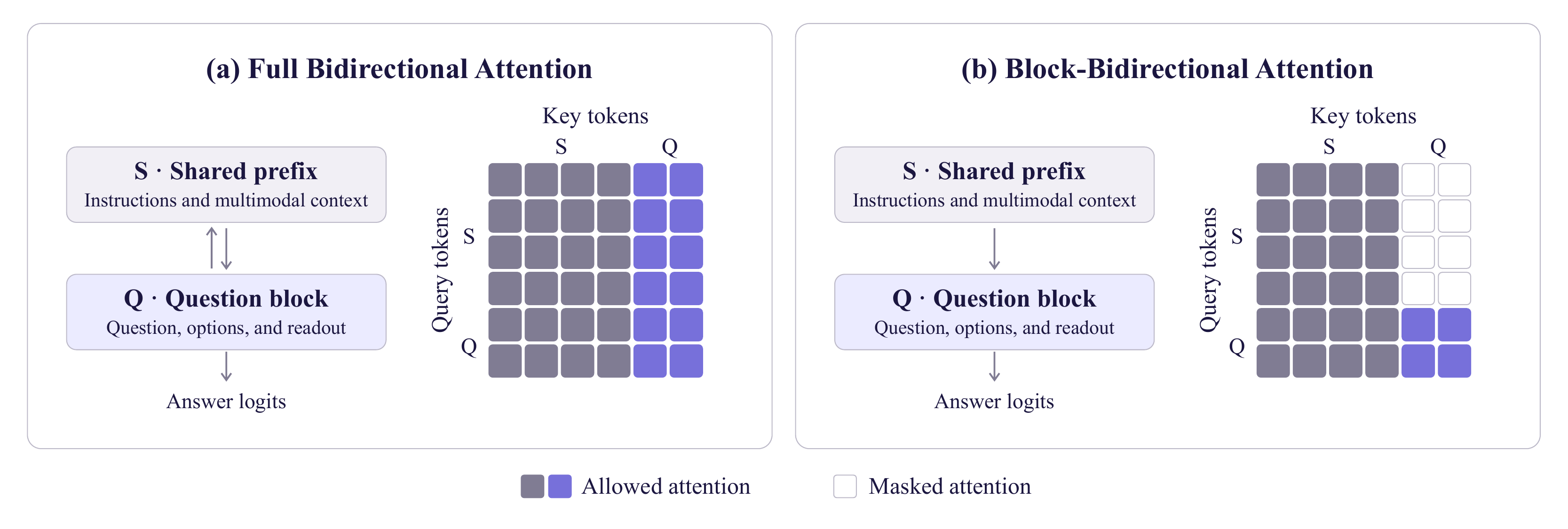}
  \caption{\textbf{Single-question masks for Full Attention layers.} Rows are queries and columns are keys. In (a), the shared prefix $S$ and question block $Q$ attend to the entire input. In (b), each block is internally bidirectional, and $Q$ can also attend to all of $S$. The answer logits are read at the final position of $Q$.}
  \label{fig:architecture-and-masks}
\end{figure}

\textbf{Block-bidirectional attention.}
We represent a single-question input as $[S,Q_i]$, where the shared prefix $S$ contains the fixed conversation prefix, task instructions, and textual and visual evidence, and the question block $Q_i$ contains the question-specific criteria, answer candidates, and answer prefix. Figure~\ref{fig:architecture-and-masks} compares two attention masks for the Full Attention layers. Under full bidirectional attention, every position in $[S,Q_i]$ attends to every other position, so changing the question alters the hidden states of $S$ and prevents prefix reuse across questions. Under block-bidirectional attention, each block is internally bidirectional: positions in $S$ attend only to $S$, while positions in $Q_i$ attend to both $S$ and $Q_i$. Consequently, the prefix representations remain independent of individual questions and can be computed once and reused across multiple questions, while question tokens still integrate all available evidence. Table~\ref{tab:architecture-ablation} evaluates the impact of restricting prefix visibility by comparing causal, block-bidirectional, and full bidirectional attention under a matched training setup.

\textbf{Decision head.}
Rather than adding a task-specific decision head, SingVL-S1 retains the backbone's native language modeling head to score candidate options. Because every option code is a single token within the original vocabulary, candidate logits can be read directly from the native head at the final prompt position with no extra parameters. Table~\ref{tab:readout-ablation} compares this design with an independent linear readout head.

\subsection{Training}
\label{sec:method-training}
Building on this architecture, we train modality-specialized experts with single-token supervision over unified System-1 prompts, and merge them into a unified model at each scale.

\subsubsection{Training Targets}
\textbf{From System-1 examples to training prompts.}
We convert each System-1 example from Section~\ref{sec:decision-example-construction} into a single-question prompt. A fixed instruction asks for the correct option code. The prompt combines the shared evidence with the current question, aligns images with their placeholders in the original order, and appends the options. It ends at the answer prefix. The answer and target are used only for supervision, so bidirectional attention cannot read the ground-truth answer.

\textbf{Option encoding and target alignment.}
For a question with $K$ options, where $2\leq K\leq 256$, we assign single-token codes such as \texttt{AA}, \texttt{AB}, and \texttt{AC} in candidate order. Each code denotes a position, with its meaning supplied by the corresponding option text. When we shuffle the candidates, we apply the same permutation to their targets.

\subsubsection{Multi-Stage Training}
Full bidirectional attention allows the question to influence how the model encodes the evidence. Switching to block-bidirectional attention at inference enables prefix reuse but can reduce decision quality. To narrow this gap, we use the predictions of a model trained with full bidirectional attention to supervise a student under both masks.

\textbf{Stage 1: SFT with full bidirectional attention.}
We apply a full bidirectional mask in the Full Attention layers. The GDN layers remain causal in both stages. At the final position of each prompt $x$, the native LM head produces a logit $z_v$ for each token $v$ in the vocabulary $\mathcal{V}$. Given candidate codes $c_i$ and target probabilities $q_i$, we minimize the full-vocabulary cross-entropy
\begin{equation}
  \mathcal{L}_{\mathrm{sup}}(x,q)
  = -\sum_{i=1}^{K} q_i \log
  \frac{\exp(z_{c_i})}{\sum_{v\in\mathcal{V}}\exp(z_v)}.
\end{equation}
For questions with a single correct option, we apply label smoothing~\citep{szegedy2016rethinking} by assigning $0.95$ to the correct code and $0.05/(K-1)$ to each distractor. All other tokens receive zero target probability. When packing multiple prompts into a sequence, we mask attention across examples, reset the GDN state at each boundary, and compute the loss at each answer position.

\textbf{Stage 2: Online self-distillation with mixed attention.}
We initialize a frozen teacher $\theta_0$ and a trainable student $\theta$ from the same Stage~1 checkpoint. Both models receive the same prompt. The teacher always uses full bidirectional attention. For each example in a packed sequence, we independently select full or block-bidirectional attention for the student with equal probability.

Both models normalize their logits over the $K$ valid candidate codes. The teacher supplies the target distribution~\citep{hinton2015distilling} online, so this stage requires no additional annotations. For a prompt $x$ and a sampled student mask $m$, we minimize the KL divergence
\begin{equation}
  \mathcal{L}_{\mathrm{align}}(x,m)
  = D_{\mathrm{KL}}\!\left(
      p_{\theta_0}^{\mathrm{full}}(\cdot\mid x)
      \,\middle\|\,
      p_{\theta}^{m}(\cdot\mid x)
    \right).
\end{equation}
Under full bidirectional attention, this objective encourages the student to retain the teacher's predictions. Under block-bidirectional attention, the student learns to reproduce them from a question-independent prefix and the question block.

\subsubsection{Expert Training and Merging}

To mitigate the cross-modal trade-offs between text reasoning and visual understanding caused by joint training, we adopt a \textit{sample-train-merge} paradigm. Specifically, we first \textbf{sample} capability-specific data mixtures from the central decision data pool, curating dedicated subsets tailored for different objectives. Next, we independently \textbf{train} specialized experts on each sampled mixture. Finally, we merge the trained experts at each parameter scale into a single unified model via SVC~\citep{SVC2026}, seamlessly integrating their complementary strengths without altering the model architecture or introducing any inference overhead.

\begin{figure}[htbp]
  \centering
  \includegraphics[width=0.8\linewidth]{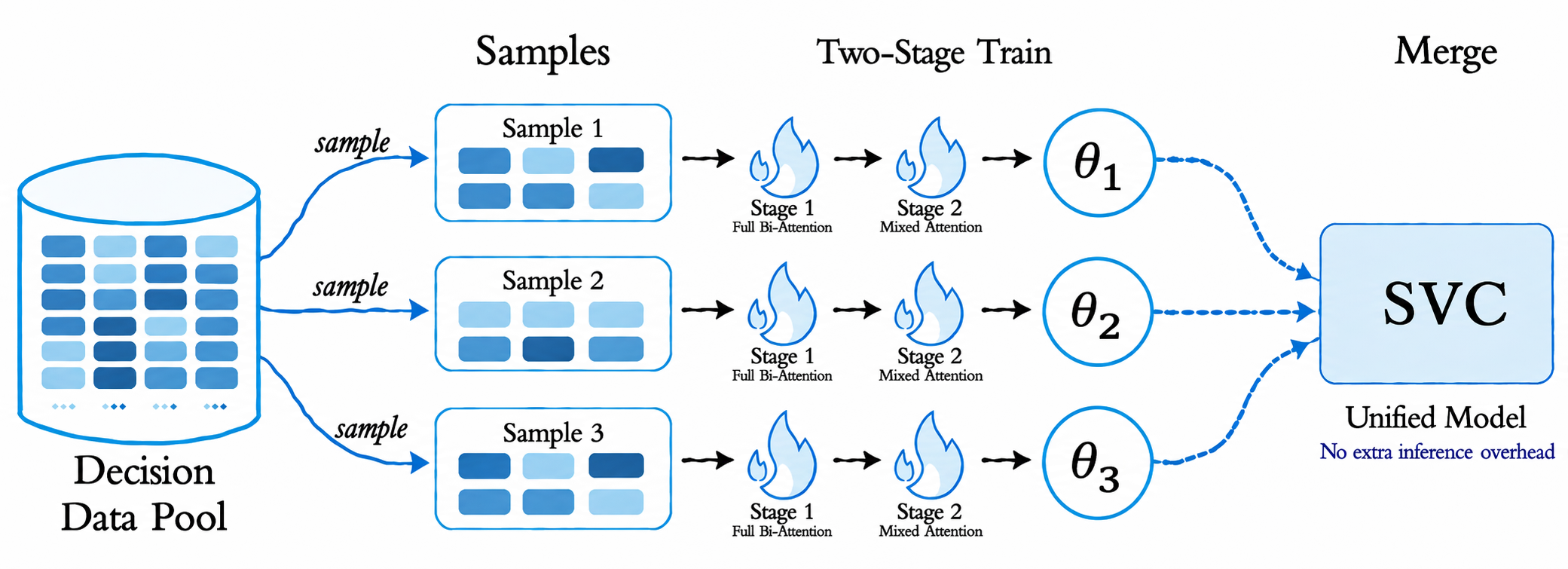}
  \caption{\textbf{Overview of the \textit{sample-train-merge} training paradigm.}}
  \label{fig:model-training}
\end{figure}

\subsection{Inference}
\label{sec:method-inference}

At inference time, SingVL-S1 accelerates multi-question serving by packing independent questions over a shared prefix in a single forward pass. Below, we introduce the inference template and our parallel decision mechanism, including RI-Mask, position encoding, and GDN state isolation.

\subsubsection{Inference Template}
\begin{figure}[htbp]
  \centering
  \includegraphics[width=\linewidth]{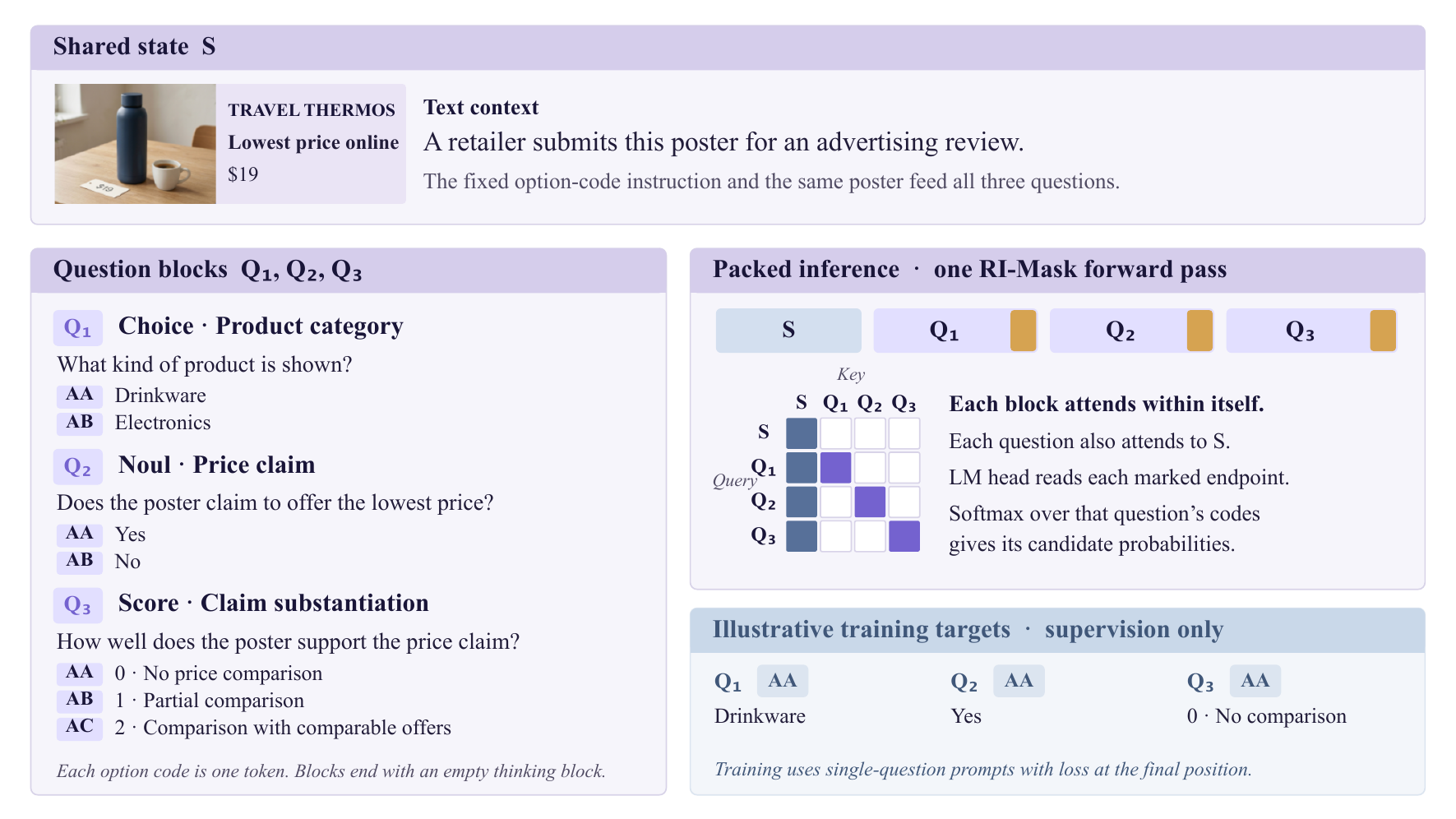}
  \caption{\textbf{SingVL-S1 inference template and candidate readout.} Three question blocks use the same poster and text as evidence. In packed inference, RI-Mask lets each question attend to the shared prefix and its own block. Shaded option codes are single tokens. The lower-right panel shows illustrative supervision targets for the corresponding single-question training prompts.}
  \label{fig:inference-template}
\end{figure}

As illustrated in Figure~\ref{fig:inference-template}, each decision request is formatted as a structured prompt $[S,Q_i]$. The shared prefix $S$ contains the fixed task instruction and the shared input context. Each question block $Q_i$ then appends the question-specific query under \texttt{Question}, lists candidate options as one single-token code--description pair per line under \texttt{Options}, and ends at the assistant answer prefix for direct logit readout.


\subsubsection{Hybrid Efficient Inference}
To balance accuracy and efficiency in practice, SingVL-S1 adapts its inference to each request, prioritizing decision accuracy for a single question and serving efficiency when multiple questions share the same context.

\textbf{Single-question inference.} When a request contains only a single question $[S,Q_1]$, SingVL-S1 enables full bidirectional attention in its Full Attention layers, allowing the shared context $S$ and the question block $Q_1$ to attend to each other to maximize decision accuracy.

\textbf{Multi-question parallel inference.}
For multi-question inference, we apply RI-Mask~\citep{singguard2026} with block-bidirectional attention (Section~\ref{sec:method-architecture}) to pack $n$ questions over the same context into a single sequence $[S,Q_1,\ldots,Q_n]$. The mask enforces
\begin{equation}
V(S)=S, \qquad V(Q_i)=S\cup Q_i,
\end{equation}
where $V(X)$ denotes the tokens visible to block $X$ in each Full Attention layer. This keeps all question branches strictly isolated across layers, allowing $S$ to be encoded once and all $n$ questions to be answered in parallel within a single forward pass.


\textbf{Efficient RI-Mask execution.}
We decompose RI-Mask into two variable-length FlashAttention-3 calls without materializing a dense attention mask. The first computes bidirectional self-attention independently within $S$ and each $Q_i$, while the second computes cross-attention from all question blocks to a single set of shared prefix keys and values. For each query token and attention head, let $o_S$ and $o_{Q_i}$ denote the respective attention outputs, and $\ell_S$ and $\ell_{Q_i}$ their log-sum-exp normalizers. We merge the outputs using
\begin{equation}
\alpha=\sigma(\ell_S-\ell_{Q_i}), \qquad
o=\alpha o_S+(1-\alpha)o_{Q_i},
\end{equation}
where $\sigma$ denotes the sigmoid function. This decomposition exactly recovers the joint softmax over $S\cup Q_i$ in real arithmetic while eliminating cross-question attention computation.

\textbf{Position and state isolation.}
To preserve equivalence with independent $[S,Q_i]$ evaluations under the same RI-Mask, we decouple logical position IDs from physical offsets so that each $Q_i$ starts from the end of $S$, regardless of preceding questions. For the causally recurrent GDN layers, we compute and store the terminal recurrent state of $S$ once in FP32. Each question branch independently initializes its recurrence from this shared state and performs subsequent updates locally. The causal convolution directly accesses the required history from the tail of $S$, avoiding explicit replication of convolution caches across branches.

\textbf{Computational complexity.}
Let $s=|S|$ and $q_i=|Q_i|$. Compared with independently evaluating $n$ questions under RI-Mask, our packed execution reduces the number of query--key pairs per attention head from
\begin{equation}
ns^2+\sum_{i=1}^{n}q_i(s+q_i)
\quad\text{to}\quad
s^2+\sum_{i=1}^{n}q_i(s+q_i).
\end{equation}
Meanwhile, the number of tokens processed by GDN layers, feed-forward networks, and token-wise projections decreases from $ns+\sum_i q_i$ to $s+\sum_i q_i$. These savings are particularly significant for long multimodal contexts shared across many questions.

\textbf{Selective FP8 quantization.}
In our FP8 serving configuration, we use Humming~\citep{humming2026} for the feed-forward projections, including expert projections in MoE variants. We quantize weights at model load time and activations at runtime, both to FP8 E4M3 (W8A8). To reduce sensitivity to outliers, we apply matching blockwise Hadamard transforms of size 32 to both operands before quantization. The vision encoder, attention and GDN projections, and output head retain BF16 weights.

\textbf{Batch-invariant execution.}
Even with strict question isolation, changes in batch composition can alter the order of floating-point reductions. To stabilize candidate probabilities across packing layouts, we enable SGLang's deterministic inference mode, which uses batch-invariant kernels for supported matrix multiplications and reductions. We also fix the number of key--value splits to one in both FlashAttention-3 calls, avoiding batch-dependent reductions across splits.


\textbf{Per-question readout.}
At the final valid position of each branch $Q_i$, we normalize the logits of its valid candidates via softmax. From this distribution, \emph{Choice} selects the top-probability option, \emph{Noul} reports the probability that the proposition holds, and \emph{Score} computes the expected rating $\sum_k p_k r_k$ over ordered levels $r_k$. Final outputs  are returned in the original question order, while questions that depend on earlier decisions are executed sequentially in dependency order.

\section{Evaluation Results} 
\subsection{Experimental Setup}

\subsubsection{Evaluation Benchmarks}

\textbf{Decision Index.}
The Decision Index (DI) evaluates decision models on separate Text and Vision tracks~\citep{decisionindex2026snapshot}.
The public Text suite comprises 42 benchmarks spanning knowledge and reasoning, language understanding, retrieval and classification, tools and automation, and the arts. Of these, 37 contribute to the index.
The Vision suite spans 11 public benchmarks covering spatial perception, real-world photographs, documents and charts, web interfaces, content moderation, and expert reasoning.
Both tracks report a Public score that aggregates benchmark scores after correcting for chance.
The Text Full score draws exclusively on private evaluations, assigning 60\% of the weight to skills covered by the public suite and 40\% to new domains.
The Vision Full score weights public and private evaluations equally.

\textbf{Public Bench.}
To complement DI, we assemble a suite of five public benchmarks that support reproducible comparisons across text and vision tasks.
All models receive the same 6,878 text requests. Each multimodal model processes 23,502 requests across both modalities.
\begin{itemize}
  \item \textbf{TandemBench}~\citep{li2026tandembench} evaluates multi-agent collaboration across 200 scenarios. Models either select an answer or determine whether the correct answer is among the options. We evaluate each item under four rotations of the answer options and report decision accuracy (DA) and verification accuracy (VA). VA gives equal weight to detecting when the correct option has been removed and recognizing when it remains available.
  \item \textbf{JudgeBench}~\citep{tan2024judgebench} tests whether a model can identify the better of two responses to questions spanning factual knowledge, reasoning, mathematics, and coding. To account for position bias, we present each pair in both orders and average the probabilities assigned to each response before selecting the winner. We report accuracy separately for the GPT-4o and Claude splits and measure how often reversing the order changes the decision.
  \item \textbf{LLMBar}~\citep{zeng2023llmbar} tests whether a model can identify which response better follows an instruction. As on JudgeBench, we average the probabilities assigned to each response across both orders. We report accuracy over all pairs and separately for the Natural and Adversarial splits.
  \item \textbf{POPE}~\citep{li2023pope} probes object hallucination by asking whether a given object appears in a COCO image~\citep{lin2014coco}. We average positive-class F1 across the random, popular, and adversarial splits. We also report accuracy and use the Brier score~\citep{brier1950verification} to assess the quality of the predicted probabilities.
  \item \textbf{MultiInpaintCOCO}~\citep{manea2026multiinpaintcoco} evaluates fine-grained visual grounding using original and edited COCO images paired with English captions. Models select the image that matches a caption or the caption that matches an image. For each task, we evaluate the original and edited targets in both option orders. A pair counts as correct only if the model answers all eight queries correctly.
\end{itemize}
Each benchmark contributes equally to the aggregate scores. We first average DA and VA for TandemBench and the two split accuracies for JudgeBench.
We then report separate averages for the three text benchmarks, the two vision benchmarks, and the full suite.

\subsubsection{Compared Baselines}

To assess both text-only and multimodal decision making at a comparable scale, we select baselines independently from the DI Text and Vision leaderboards.
We consider decision models with at least 4 billion and fewer than 5 billion parameters, excluding general-purpose generative models and entries that DI classifies as inference techniques.
On each track, we select the ten eligible baselines with the highest Full scores, regardless of whether they report results on the other track.
Three models appear in both groups, yielding 17 distinct baselines.

\subsection{Overall Performance}
\subsubsection{Decision Index}
Overall, SingVL-S1 4B achieves state-of-the-art Full scores on both DI Text and DI Vision among the 4B-class decision models in Table~\ref{tab:decision-index-4b}.
On Text, SingVL-S1 4B scores 59.35, 0.10 points ahead of \mbox{PKU-KCL-Meteor-4B} v1.5. This difference falls within the DI tie threshold, so the two models share the same rank.
The lead is larger on Vision, where SingVL-S1 4B scores 71.18, surpassing the strongest baseline, peshtur, by 3.30 points.

SingVL-S1 4B achieves both results with a single checkpoint for text-only and multimodal decision making.
Of the two leading baselines, \mbox{PKU-KCL-Meteor-4B} v1.5 supports only text inputs, while peshtur has published DI results only on Vision.
When we restrict the comparison to the six baselines with scores on both tracks, the lead widens to 3.46 points over \mbox{DawDun-4B} v1 on Text Full and 4.60 points over \mbox{Valen-Decision} 1.5 4B on Vision Full.
SingVL-S1 4B also ranks third on Text Public and second on Vision Public, making it the only model in Table~\ref{tab:decision-index-4b} to place in the top three across all four metrics.

\begin{table}[!htbp]
\centering
\small
\captionsetup{position=top,skip=5pt}
\caption{\textbf{Decision Index results for 4B-class decision models.} Full and Public scores are from the DI Text~0.4.1 and Vision~0.4 leaderboards as of December 12, 2026~\citep{decisionindex2026snapshot}. Each group is sorted by Full score. A dash indicates that the model does not support the corresponding input modality or that DI reports no score for that track. Bold and underline mark the top two scores per column.}
\label{tab:decision-index-4b}
\setlength{\tabcolsep}{6.5pt}
\renewcommand{\arraystretch}{1.02}
\begin{tabularx}{\linewidth}{>{\raggedright\arraybackslash}Xccccc}
\toprule
 & & \multicolumn{2}{c}{Text} & \multicolumn{2}{c}{Vision} \\
\cmidrule(lr){3-4}\cmidrule(lr){5-6}
Model & Params (B) & Full $\uparrow$ & Public $\uparrow$ & Full $\uparrow$ & Public $\uparrow$ \\
\midrule
\rowcolor{OurModelRow} SingVL-S1 4B (Ours)~\citep{inclusionai2026singvls14b} & 4.54 & \textbf{59.35} & 70.95 & \textbf{71.18} & \underline{77.33} \\
\midrule
\multicolumn{6}{c}{\textit{Top 10 baselines by Text Full score}} \\
\midrule
PKU-KCL-Meteor-4B v1.5~\citep{chiranko2026meteor4b} & 4.54 & \underline{59.25} & 69.43 & \textemdash & \textemdash \\
Starlord 4B v2.1 Preview~\citep{xsdfasfgsa2026starlord4b} & 4.54 & 58.12 & \textbf{77.86} & \textemdash & \textemdash \\
Domr-Decide-Loop-4B v1~\citep{runelab2026domr4b} & 4.54 & 57.31 & 63.89 & \textemdash & \textemdash \\
Adjudex-4B v7~\citep{newsbang2026adjudex4b} & 4.54 & 57.25 & 68.01 & \textemdash & \textemdash \\
KnowLine 4B Gen5.5~\citep{pelaai2026knowline4b} & 4.66 & 55.99 & 66.76 & \textemdash & \textemdash \\
DawDun-4B v1~\citep{doffe2026dawdun} & 4.54 & 55.89 & 68.50 & 65.50 & 73.17 \\
eshbartur (Qwen3.5 4B)~\citep{plantwaterer2026eshbartur} & 4.21 & 55.57 & 63.23 & \textemdash & \textemdash \\
Perplexity Decider Flash v1.3 (4B)~\citep{perplexity2026deciderflash13} & 4.54 & 55.14 & 63.35 & 65.18 & 71.50 \\
StartLux-Decision v1.1 4B~\citep{startlux2026decision4b} & 4.66 & 54.80 & 67.81 & \textemdash & \textemdash \\
Perplexity Decider Flash v1.2 (4B)~\citep{perplexity2026deciderflash12} & 4.54 & 54.29 & 60.06 & 66.02 & 72.55 \\
\midrule
\multicolumn{6}{c}{\textit{Top 10 baselines by Vision Full score}} \\
\midrule
peshtur~\citep{plantwaterer2026peshtur} & 4.54 & \textemdash & \textemdash & \underline{67.88} & 75.68 \\
Piccolo 4B VL~\citep{agentscope2026piccolo4bvl} & 4.66 & \textemdash & \textemdash & 67.46 & 71.42 \\
Valen-Decision 1.5 4B~\citep{valen} & 4.55 & 49.87 & 69.01 & 66.58 & \textbf{77.81} \\
Perplexity Decider Flash v1.2 (4B)~\citep{perplexity2026deciderflash12} & 4.54 & 54.29 & 60.06 & 66.02 & 72.55 \\
LingeeJevMulti-4B-v1~\citep{ashan05252026lingee} & 4.54 & \textemdash & \textemdash & 65.89 & 72.75 \\
Cerno-VL 4B v1.0~\citep{apertixai2026cerno4bvl} & 4.54 & \textemdash & \textemdash & 65.59 & 73.41 \\
IVE-4B~\citep{illuin2026ive} & 4.54 & 52.83 & 58.51 & 65.52 & 72.06 \\
DawDun-4B v1~\citep{doffe2026dawdun} & 4.54 & 55.89 & 68.50 & 65.50 & 73.17 \\
mentat-Spice-4B~\citep{yunqu2026mentatspice} & 4.54 & 49.43 & \underline{72.83} & 65.28 & 73.00 \\
Perplexity Decider Flash v1.3 (4B)~\citep{perplexity2026deciderflash13} & 4.54 & 55.14 & 63.35 & 65.18 & 71.50 \\
\bottomrule
\end{tabularx}
\end{table}

\begin{figure}[!tbp]
  \centering
  \includegraphics[width=0.9\linewidth]{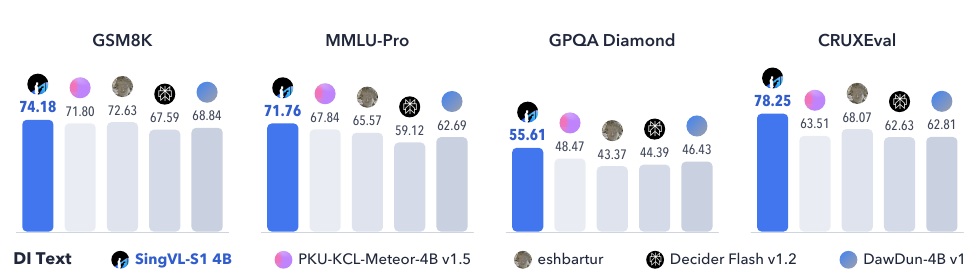}\par
  \includegraphics[width=0.9\linewidth]{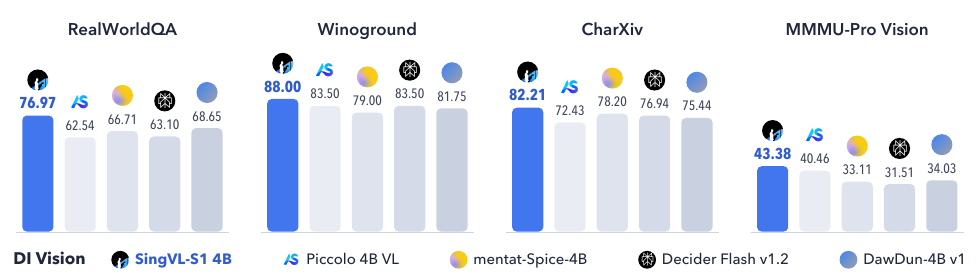}
  \caption{\textbf{4B-class decision models on selected public DI benchmarks.} The top row reports accuracy on DI~Text and the bottom row reports chance-corrected skill on DI~Vision, both scaled to 100. Each row includes four baselines from distinct publishers. Table~\ref{tab:decision-index-4b} reports the aggregate Public and Full scores.}
  \label{fig:di-selected-benchmarks}
\end{figure}

On representative benchmarks that contribute to the DI Public scores, SingVL-S1 4B also substantially outperforms several 4B-class baselines.
Figure~\ref{fig:di-selected-benchmarks} shows per-benchmark results for DI~Text in the top row and DI~Vision in the bottom row.
On CRUXEval~\citep{gu2024cruxeval}, SingVL-S1 4B leads \mbox{eshbartur} by 10.18 percentage points in accuracy when predicting program outputs.
On RealWorldQA~\citep{xai2024realworldqa}, which tests visual reasoning about everyday scenes, its chance-corrected score exceeds that of \mbox{DawDun-4B}~v1 by 8.32 points.

\subsubsection{Public Bench}
With a single checkpoint, SingVL-S1 4B achieves the highest text, vision, and overall averages in Table~\ref{tab:public-bench-4b}.
Its five-benchmark average of 78.47 exceeds that of the strongest baseline, \mbox{DawDun-4B} v1, by 2.22 points.
SingVL-S1 4B is the only model to rank in the top two on four of the five benchmarks.

Across the three text benchmarks, SingVL-S1 4B ranks first among 18 models and leads the strongest text-only baseline, \mbox{Domr-Decide-Loop-4B} v1, by 2.57 points on average.
Its advantage is particularly clear in pairwise response evaluation.
On JudgeBench, it ranks first on both the GPT-4o and Claude splits, leading the strongest competitor on each by at least 2.59 percentage points.
These judgments are consistent across response orders. Reversing the order changes fewer than 9\% of the decisions on each split.

SingVL-S1 4B also ranks first among multimodal models on LLMBar, where the judge must identify which response better follows a given instruction.
Only the text-only KnowLine 4B Gen5.5 scores higher.
When the task shifts to collaborative decision making on TandemBench, SingVL-S1 4B outperforms KnowLine by 18.06 percentage points in decision accuracy.
SingVL-S1 4B ranks fifth on TandemBench overall, leaving room for improvement in answer verification.

\filbreak
SingVL-S1 4B earns the highest vision average among the 12 multimodal models through consistently strong performance on object hallucination detection and fine-grained visual grounding.
While peshtur leads on POPE and \mbox{Cerno-VL} 4B v1.0 leads on MultiInpaintCOCO, SingVL-S1 4B ranks second on both benchmarks, within half a point of each leader.
On MultiInpaintCOCO, it surpasses peshtur by 4.31 percentage points in strict pair accuracy.
SingVL-S1 4B also ranks first on the caption selection task, which requires identifying the correct caption for both the original and the edited image in both option orders.

\begin{table}[!htb]
\centering
\footnotesize
\captionsetup{position=top,skip=5pt}
\caption{\textbf{External public benchmark results for 4B-class decision models.} Text benchmarks report TandemBench Decision/Verification Accuracy (TB DA/VA), JudgeBench GPT-4o and Claude swap-averaged accuracy (JB 4o/Cl.), and LLMBar Overall swap-averaged accuracy. Vision benchmarks report POPE Macro F1 and MultiInpaintCOCO Strict 8/8 accuracy (MICOCO). Macro Avg columns report equal-weight averages over the three text benchmarks (Text), two vision benchmarks (Vis.), and all five benchmarks (All-5). Multimodal baselines are sorted by All-5 Avg and text-only baselines by Text Avg. A dash indicates text-only models. Bold and underline mark the top two scores per column.}
\label{tab:public-bench-4b}
\setlength{\tabcolsep}{1.8pt}
\renewcommand{\arraystretch}{1.03}
\begin{tabularx}{\linewidth}{@{}>{\raggedright\arraybackslash}Xcccccccccc@{}}
\toprule
 & \multicolumn{5}{c}{Text Benchmarks} & \multicolumn{2}{c}{Vision Benchmarks} & \multicolumn{3}{c}{Macro Avg} \\
\cmidrule(lr){2-6}\cmidrule(lr){7-8}\cmidrule(lr){9-11}
Model & TB DA & TB VA & JB 4o & JB Cl. & LLMBar & POPE & MICOCO & Text & Vis. & All-5 \\
\midrule
\rowcolor{OurModelRow} SingVL-S1 4B (Ours)~\citep{inclusionai2026singvls14b} & 59.62 & 53.34 & \textbf{80.00} & \textbf{72.59} & \underline{87.11} & \underline{89.99} & \underline{82.48} & \textbf{73.30} & \textbf{86.23} & \textbf{78.47} \\
\midrule
\multicolumn{11}{c}{\textit{Multimodal baselines (Text + Vision)}} \\
\midrule
DawDun-4B v1~\citep{doffe2026dawdun} & \underline{62.06} & 55.50 & 74.86 & 67.04 & 80.91 & 88.57 & 82.06 & 70.21 & 85.31 & \underline{76.25} \\
Piccolo 4B VL~\citep{agentscope2026piccolo4bvl} & \textbf{62.88} & 52.25 & 72.86 & 62.22 & 85.68 & 88.97 & 81.43 & 70.26 & 85.20 & 76.24 \\
Perplexity Decider Flash v1.3 (4B)~\citep{perplexity2026deciderflash13} & 49.81 & \underline{55.66} & 74.29 & 65.93 & 85.44 & 88.01 & 81.95 & 69.43 & 84.98 & 75.65 \\
Cerno-VL 4B v1.0~\citep{apertixai2026cerno4bvl} & 55.00 & 52.66 & 73.43 & 62.22 & 82.10 & 89.27 & \textbf{82.69} & 67.92 & \underline{85.98} & 75.14 \\
IVE-4B~\citep{illuin2026ive} & 55.38 & 53.37 & 73.14 & 66.30 & 80.91 & 88.31 & 81.74 & 68.33 & 85.03 & 75.01 \\
StartLux-Decision v1.1 4B~\citep{startlux2026decision4b} & 54.12 & 52.22 & 73.43 & 66.67 & 79.71 & 87.54 & 80.48 & 67.64 & 84.01 & 74.19 \\
peshtur~\citep{plantwaterer2026peshtur} & 52.38 & 50.41 & 68.29 & 62.59 & 83.29 & \textbf{90.48} & 78.17 & 66.71 & 84.33 & 73.76 \\
LingeeJevMulti-4B-v1~\citep{ashan05252026lingee} & 49.69 & 52.69 & 71.43 & 65.19 & 77.80 & 88.42 & 81.85 & 65.77 & 85.13 & 73.51 \\
Perplexity Decider Flash v1.2 (4B)~\citep{perplexity2026deciderflash12} & 49.25 & 52.75 & 71.43 & 64.44 & 78.04 & 88.35 & 82.06 & 65.66 & 85.20 & 73.48 \\
mentat-Spice-4B~\citep{yunqu2026mentatspice} & 60.50 & 54.37 & 72.29 & 69.26 & 70.88 & 89.70 & 78.38 & 66.36 & 84.04 & 73.43 \\
Valen-Decision 1.5 4B~\citep{valen} & 43.44 & 50.03 & 71.43 & 63.33 & 65.16 & 89.73 & 80.48 & 59.76 & 85.11 & 69.90 \\
\midrule
\multicolumn{11}{c}{\textit{Text-only baselines}} \\
\midrule
Domr-Decide-Loop-4B v1~\citep{runelab2026domr4b} & 50.81 & \textbf{56.81} & 75.71 & 67.78 & 86.63 & \textemdash & \textemdash & \underline{70.73} & \textemdash & \textemdash \\
Adjudex-4B v7~\citep{newsbang2026adjudex4b} & 52.06 & 50.62 & \underline{77.14} & 68.52 & 83.77 & \textemdash & \textemdash & 69.31 & \textemdash & \textemdash \\
PKU-KCL-Meteor-4B v1.5~\citep{chiranko2026meteor4b} & 60.44 & 53.56 & 72.57 & 64.07 & 81.15 & \textemdash & \textemdash & 68.82 & \textemdash & \textemdash \\
Starlord 4B v2.1 Preview~\citep{xsdfasfgsa2026starlord4b} & 56.31 & 52.50 & 74.57 & \underline{70.00} & 79.47 & \textemdash & \textemdash & 68.72 & \textemdash & \textemdash \\
KnowLine 4B Gen5.5~\citep{pelaai2026knowline4b} & 41.56 & 51.41 & 72.86 & 65.19 & \textbf{89.26} & \textemdash & \textemdash & 68.26 & \textemdash & \textemdash \\
eshbartur (Qwen3.5 4B)~\citep{plantwaterer2026eshbartur} & 39.12 & 50.00 & 70.00 & 67.41 & 85.44 & \textemdash & \textemdash & 66.23 & \textemdash & \textemdash \\
\bottomrule
\end{tabularx}
\end{table}

\subsection{Local Inference Latency}
When multiple questions share the same input state, RI-Mask reduces latency relative to batching with request-local prefix caching.
With block-bidirectional attention, RI-Mask encodes the shared prefix once and evaluates independent question branches in parallel within a single forward pass.

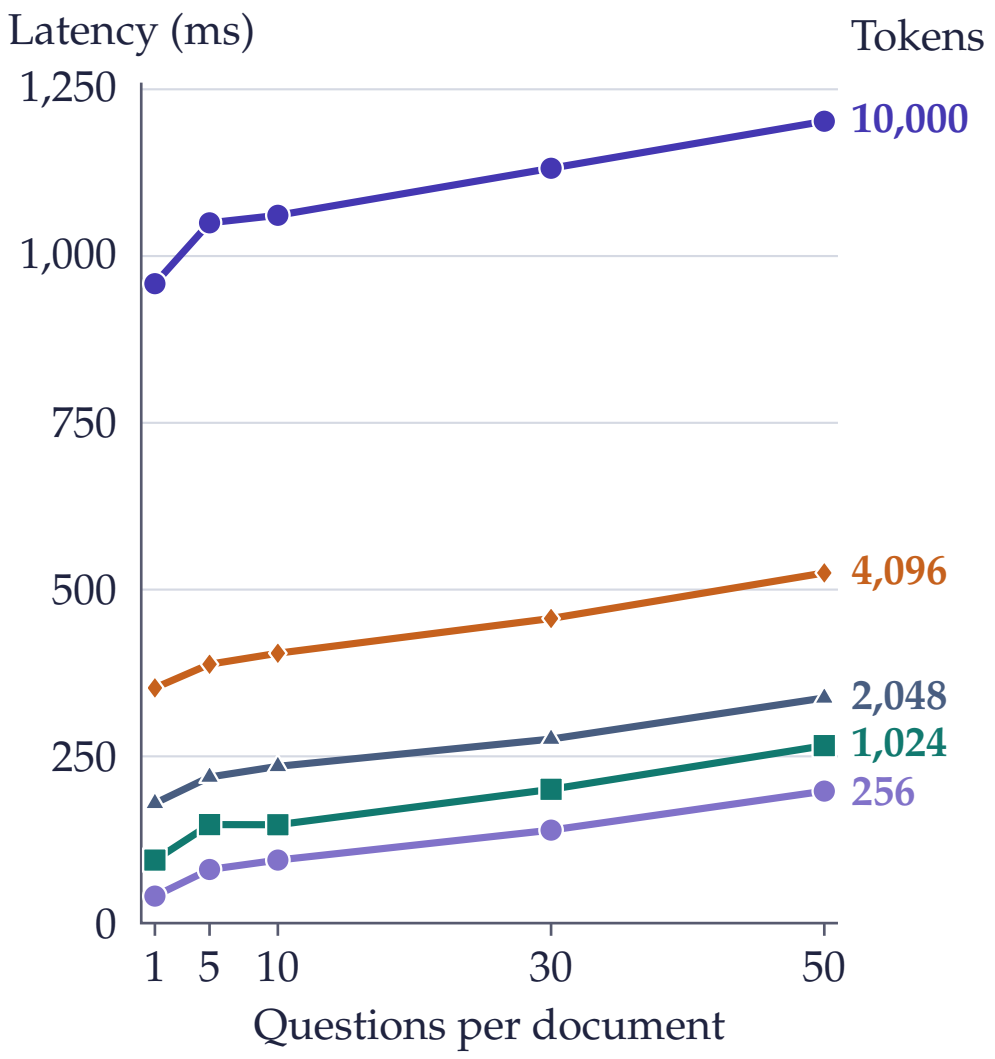
\begin{figure}[!htbp]
  \centering
  \captionsetup{skip=5pt}
\begingroup
\usetikzlibrary{plotmarks}
\definecolor{riInk}{HTML}{1F233F}
\definecolor{riRule}{HTML}{BEC4D4}
\definecolor{riAccent}{HTML}{4437B2}
\definecolor{riLow}{HTML}{8172C9}
\definecolor{riMid}{HTML}{11796F}
\definecolor{riSlate}{HTML}{485D80}
\definecolor{riWarm}{HTML}{C6611D}
\resizebox{\linewidth}{!}{%
\begin{tikzpicture}[x=1pt,y=-1pt,inner sep=0pt,outer sep=0pt,
    text=riInk,font=\fontsize{8.1}{10}\selectfont,
    title/.style={font=\fontsize{9.6}{11}\selectfont\bfseries},
    data/.style={anchor=east},
    head/.style={font=\fontsize{8}{10}\selectfont\bfseries}]
  \path[use as bounding box] (0,0) rectangle (470,211);
  \node[title] at (133,6) {(a) Inference latency (ms)};
  \node[title] at (375,6) {(b) RI-Mask scaling};

  \fill[OurModelRow!65] (184,16) rectangle (267,208);
  \fill[riAccent!15] (35,162.667) rectangle (267,174);
  \draw[riInk,line width=.64pt] (0,16)--(267,16) (0,208)--(267,208);
  \draw[riInk,line width=.44pt] (0,38)--(267,38);
\node[head] at (17,27) {Tokens};
\node[head] at (45,27) {$Q$};
\node[head] at (98,21) {Uncached};
\draw[riRule,line width=.4pt] (57,26)--(139,26);
\node at (76,32) {Serial};
\node at (119,32) {Batch};
\node[head,align=center] at (162,27) {Cached\\batch};
\node[head,text=riAccent] at (205,27) {RI-Mask};
\node[head,text=riAccent] at (246,27) {Speedup};
\foreach \y in {72,106,140,174}
\draw[riRule,line width=.42pt] (0,\y)--(267,\y);
\foreach \y/\lengthlabel in {55/{1,024},89/{2,048},123/{4,096},157/{10,000},191/{30,000}}
\node[head] at (17,\y) {\lengthlabel};

\newcommand{\latencyrow}[7]{%
\begin{scope}[shift={(0,{38+(#1+0.5)*34/3})}]
\node[data] at (50,0) {#2};
\node[data] at (93,0) {#3};
\node[data] at (136,0) {#4};
\node[data] at (179,0) {#5};
\node[data,text=riAccent] at (220,0) {#6};
\node[data,text=riAccent] at (263,0) {\textbf{#7}$\times$};
\end{scope}}
\latencyrow{0}{1}{103.2}{103.2}{105.3}{94.5}{1.11}
\latencyrow{1}{5}{519.4}{419.8}{423.8}{147.7}{2.87}
\latencyrow{2}{10}{1,040.1}{837.5}{710.6}{147.5}{4.82}
\latencyrow{3}{1}{181.5}{181.8}{183.9}{179.6}{1.02}
\latencyrow{4}{5}{910.8}{813.2}{672.0}{219.0}{3.07}
\latencyrow{5}{10}{1,825.5}{1,623.8}{791.1}{235.0}{3.37}
\latencyrow{6}{1}{365.2}{365.9}{368.4}{352.6}{1.04}
\latencyrow{7}{5}{1,824.5}{1,689.3}{740.3}{388.1}{1.91}
\latencyrow{8}{10}{3,649.4}{3,356.7}{818.2}{404.6}{2.02}
\latencyrow{9}{1}{969.4}{968.9}{974.8}{958.6}{1.02}
\latencyrow{10}{5}{4,843.6}{4,770.6}{1,856.5}{1,049.8}{1.77}
\latencyrow{11}{10}{9,684.4}{9,512.3}{2,452.4}{1,061.1}{2.31}
\latencyrow{12}{1}{4,313.4}{4,314.5}{4,325.4}{4,279.4}{1.01}
\latencyrow{13}{5}{21,567.9}{21,528.8}{6,677.9}{4,733.8}{1.41}
\latencyrow{14}{10}{43,138.5}{43,053.8}{6,816.3}{4,761.7}{1.43}

\node[anchor=west] at (282,20.5) {Latency (ms)};
\node[anchor=west] at (440,20.5) {Tokens};
\begin{scope}[shift={(307,187)},x=2.56pt,y=0.125pt]
\foreach \v/\tick in {0/0,250/250,500/500,750/750,1000/{1,000},1250/{1,250}}{
\draw[riRule!65,line width=.4pt] (0,\v)--(51,\v);
\node[anchor=east] at (-1.8,\v) {\tick};}
\draw[riInk!75,line width=.5pt] (0,1260)--(0,0)--(51,0);
\foreach \q in {1,5,10,30,50}{
\draw[riInk!75,line width=.5pt] (\q,0)--(\q,-19);
\node at (\q,-65) {\q};}
\node at (25.5,-159) {Questions per document};
\newcommand{\latencyseries}[5]{%
\draw[draw=#1,line width=1.34pt,line join=round]
plot[mark=#2,mark size=2.20pt,mark options={fill=#1,draw=white,line width=.43pt}]
coordinates {#5};
\node[anchor=west,text=#1,font=\fontsize{8}{9}\selectfont\bfseries] at (52,#4) {#3};}
\latencyseries{riLow}{*}{256}{197.9}{(1,40.5) (5,80.4) (10,94.5) (30,139.4) (50,197.9)}
\latencyseries{riMid}{square*}{1,024}{266.1}{(1,94.5) (5,147.7) (10,147.5) (30,200.6) (50,266.1)}
\latencyseries{riSlate}{triangle*}{2,048}{337.6}{(1,179.6) (5,219.0) (10,235.0) (30,275.9) (50,337.6)}
\latencyseries{riWarm}{diamond*}{4,096}{525.0}{(1,352.6) (5,388.1) (10,404.6) (30,456.7) (50,525.0)}
\latencyseries{riAccent}{*}{10,000}{1202.1}{(1,958.6) (5,1049.8) (10,1061.1) (30,1131.6) (50,1202.1)}
\end{scope}
\end{tikzpicture}%
}
\endgroup
  \caption{\textbf{Local inference latency of SingVL-S1 4B.} Median latency over three runs per setting with $Q$ questions per shared input state. (a) Comparison across four inference strategies; speedup is relative to prefix-cached batching. (b) RI-Mask scaling from 1 to 50 questions across five shared state lengths from the same benchmark sweep.}
  \label{fig:local-latency}
\end{figure}

\begin{samepage}
We measure local API latency from request submission until all answers are returned, excluding model loading, gateway transit, and cross-host communication.
We vary the length of the synthetic text in the \texttt{state} field and the number of questions per state.
All four strategies use identical SingVL-S1 4B weights, inputs, and per-question prompts.
We run a customized SGLang engine in BF16 on a single 96\,GiB \mbox{PPU-ZW810E} accelerator with tensor parallelism set to one.

\par\nopagebreak
\textbf{Inference strategies.}
The speedup of RI-Mask over prefix-cached batching increases with the number of questions at every state length tested in Figure~\ref{fig:local-latency}(a).
The four strategies have similar latency for a single question. With ten questions, the speedup ranges from $1.43\times$ to $4.82\times$.
In the highlighted setting with 10,000 shared state tokens, RI-Mask returns all ten answers in 1,061.1\,ms, a $2.31\times$ speedup over prefix-cached batching and a $9.13\times$ speedup over uncached serial inference.

\end{samepage}
\textbf{Scaling with question count.}
With RI-Mask, additional questions have a smaller proportional effect on latency as the shared input state grows longer.
Across the five state lengths in Figure~\ref{fig:local-latency}(b), increasing the question count tenfold from 5 to 50 adds at most 152.3\,ms to median latency.
For a 10,000-token state, median latency rises by only 14.5\%, from 1,049.8 to 1,202.1\,ms.

\section{Discussions}

\subsection{Base Model Selection}
Many multimodal decision models, including Perplexity Decider Flash, d3-mini, and DawDun-4B, are built on Qwen backbones~\citep{perplexity2026deciderflash12,d3_mini_2026,doffe2026dawdun}.
For SingVL-S1, we sought to improve performance on tasks that require combining evidence across image regions while preserving accuracy on text-only tasks.
We therefore evaluated Zooming without Zooming v2 (ZwZ2)~\citep{wei2026zooming}, a family of Qwen models trained with reinforcement learning to identify visual details and reason about their relationships across regions.

\textbf{Experimental setup.}
At 4B, we compare ZwZ2-4B with its parent model, Qwen3.5-4B~\citep{qwen2026qwen35}.
At 27B, we use Qwen3.8-27B~\citep{qwen2026qwen3827b} as a same-size baseline for ZwZ2-27B, whose zero-shot checkpoint is based on Qwen3.6-27B~\citep{qwen2026qwen3627b}.
Table~\ref{tab:base-model-comparison} reports DI Public Scores before and after decision training on 250k examples.

\textbf{Results.}
ZwZ2 improves on the Qwen baselines in both modalities at each scale.
After training on the same multimodal data, ZwZ2-4B widens its lead over Qwen3.5-4B from 0.92 to 2.81 points on Vision and from 1.58 to 3.30 points on Text.
At 27B, the trained ZwZ2 model outperforms Qwen3.8-27B by 2.43 points on Vision and 1.59 points on Text.
These results support our choice of ZwZ2 for both sizes of SingVL-S1.

\begin{table}[!htb]
  \centering
  \small
  \captionsetup{position=top,skip=5pt}
  \caption{\textbf{DI Text and Vision Public Scores for 4B and 27B backbones.} Bold indicates the higher score in each same-size comparison. The initialization of the trained ZwZ2-27B is unspecified.}
  \label{tab:base-model-comparison}
  \renewcommand{\arraystretch}{1.14}
  \setlength{\tabcolsep}{8pt}
  \begin{tabularx}{\linewidth}{lX*{4}{>{\centering\arraybackslash}p{0.105\linewidth}}}
    \toprule
    & & \multicolumn{2}{c}{Zero-shot} & \multicolumn{2}{c}{Trained on 250k examples} \\
    \cmidrule(lr){3-4}\cmidrule(lr){5-6}
    Scale & Backbone & Text & Vision & Text & Vision \\
    \midrule
    4B & Qwen3.5-4B & 28.26 & 43.66 & 36.33 & 63.13 \\
    \rowcolor{OurModelRow} 4B & ZwZ2-4B & \textbf{29.84} & \textbf{44.58} & \textbf{39.63} & \textbf{65.94} \\
    \midrule
    27B & Qwen3.8-27B & 46.35 & 62.16 & 54.13 & 72.16 \\
    \rowcolor{OurModelRow} 27B & ZwZ2-27B & \textbf{49.57} & \textbf{67.65} & \textbf{55.72} & \textbf{74.59} \\
    \bottomrule
  \end{tabularx}
\end{table}

\subsection{Readout Head Selection}
Decision models can map hidden states to option scores through different readout mechanisms.
Some models, such as Perplexity Decider Flash and Drex Max, train a dedicated readout head to project the hidden state at the answer position into the space of option codes~\citep{perplexity2026deciderflash12,dhankhar2026foundationdecisionmodelsdrex}.
In SingVL-S1, we reuse the backbone's native language modeling head. Each option code corresponds to a single token, so we extract the logits of the valid code tokens and apply a softmax over them to obtain option probabilities.
We investigate whether learning a separate projection for these codes improves decision performance.

To isolate the effect of the readout head, we initialized both variants from Qwen3.5-4B and used identical prompts and attention masks.
One variant scored the valid codes using the native head, which shares weights with the input embeddings. The other used an independent linear head with a separate weight vector for each code.
We trained both variants for three epochs at two data scales, 1M and 7M examples.
Since both training sets contained only text, we restricted the comparison to DI Text. Table~\ref{tab:readout-ablation} reports the Public Score after each epoch.

The independent head provided no sustained advantage at either training scale.
With 1M examples, it led after the first epoch, but the native head overtook it in the second and finished 0.30 points ahead.
With 7M examples, the native head led throughout training and finished 0.66 points ahead.
Based on these results, we retain the native language modeling head of each SingVL-S1 backbone.

\begin{table}[!htb]
  \centering
  \small
  \captionsetup{position=top,skip=5pt}
  \caption{\textbf{Readout head ablation for models initialized from Qwen3.5-4B.} For each training set size and epoch, the higher DI Text Public Score is shown in bold.}
  \label{tab:readout-ablation}
  \renewcommand{\arraystretch}{1.14}
  \setlength{\tabcolsep}{8pt}
  \begin{tabularx}{\linewidth}{p{0.205\linewidth}X*{3}{>{\centering\arraybackslash}p{0.122\linewidth}}}
    \toprule
    Training Data Size & Readout head & Epoch 1 & Epoch 2 & Epoch 3 \\
    \midrule
    1M & Independent linear head & \textbf{54.95} & 57.23 & 57.56 \\
    \rowcolor{OurModelRow} 1M & Native LM head & 54.36 & \textbf{57.92} & \textbf{57.86} \\
    \midrule
    7M & Independent linear head & 59.60 & 61.39 & 60.90 \\
    \rowcolor{OurModelRow} 7M & Native LM head & \textbf{60.13} & \textbf{62.29} & \textbf{61.56} \\
    \bottomrule
  \end{tabularx}
\end{table}

\filbreak
\subsection{Attention Mask Ablation}
RI-Mask requires the shared state to be independent of the question. We examine how this restriction affects decision quality and whether online self-distillation can recover part of the loss.

\textbf{Training and inference with the same mask.}
We trained three models from Qwen3.5-4B for three epochs on the same 1M text examples with the native LM head and the same global batch size.
Each model used a fixed mask in its Full Attention layers during training and inference. GDN remained causal throughout.

Full bidirectional attention achieved the highest DI Text Public Score at every epoch (Table~\ref{tab:architecture-ablation}, left).
At epoch 3, block-bidirectional attention retained 2.02 points of the 2.60-point gain over causal attention.

\textbf{Switching the mask at inference.}
We varied only the inference mask at each checkpoint trained with full bidirectional attention.
Switching to block-bidirectional attention reduced the score by 0.51--0.83 points across epochs, compared with 5.36--5.80 points for causal attention (Table~\ref{tab:architecture-ablation}, right).
At epoch 3, the switch to block-bidirectional attention yielded 59.74, close to the 59.88 achieved with this mask throughout training.

\begin{table}[!htb]
  \centering
  \footnotesize
  \captionsetup{position=top,skip=5pt}
  \caption{\textbf{DI Text Public Scores under different attention masks.} Training and inference masks match on the left. On the right, only the inference mask varies after full bidirectional training. $\Delta$ denotes the epoch 3 gain over causal attention. Shading marks the RI-Mask setting. Bold indicates the best score per epoch.}
  \label{tab:architecture-ablation}
  \renewcommand{\arraystretch}{1.16}
  \setlength{\tabcolsep}{3pt}
  \begin{tabularx}{\linewidth}{l*{2}{*{3}{>{\hsize=.9\hsize\linewidth=\hsize\centering\arraybackslash}X}>{\hsize=1.3\hsize\linewidth=\hsize\centering\arraybackslash}X}}
    \toprule
    \multirow{2}{*}{Attention mask}
      & \multicolumn{4}{c}{Train and Inference Mask}
      & \multicolumn{4}{c}{Inference Mask Only} \\
    \cmidrule(lr){2-5}\cmidrule(lr){6-9}
      & Epoch 1 & Epoch 2 & Epoch 3 & \mbox{$\Delta$ (Epoch 3)}
      & Epoch 1 & Epoch 2 & Epoch 3 & \mbox{$\Delta$ (Epoch 3)} \\
    \midrule
    Causal & 54.36 & 57.92 & 57.86 & 0.00 & 52.49 & 54.92 & 54.66 & 0.00 \\
    \rlap{\hspace*{-\tabcolsep}\color{OurModelRow}%
      \rule[-\dp\csname @arstrutbox\endcsname]{\linewidth}%
        {\dimexpr\ht\csname @arstrutbox\endcsname+\dp\csname @arstrutbox\endcsname\relax}}%
    Block-bidirectional & 56.73 & 59.91 & 59.88 & $+2.02$ & 57.34 & 59.84 & 59.74 & $+5.08$ \\
    Full bidirectional & \textbf{57.85} & \textbf{60.67} & \textbf{60.46} & $+2.60$
      & \textbf{57.85} & \textbf{60.67} & \textbf{60.46} & $+5.80$ \\
    \bottomrule
  \end{tabularx}
\end{table}

\textbf{Online self-distillation with mixed attention masks.}
We tested whether self-distillation~\citep{furlanello2018born} could improve block-bidirectional inference without sacrificing full bidirectional performance.
In a separate experiment, we initialized a teacher and a student from the same \mbox{Qwen3.5-4B} checkpoint trained with full bidirectional attention.
The frozen teacher always used full bidirectional attention to generate targets online.
The student matched these targets using either mask with equal probability per example.
We evaluated each checkpoint twice on DI Text, holding the weights fixed and changing only the inference mask.

Self-distillation improved both scores and narrowed the gap between the two inference masks by 35.4\% (Table~\ref{tab:attention-distillation}).
After one epoch, the DI Text Public Score rose by 0.91 points under block-bidirectional attention and by 0.24 points under full bidirectional attention, leaving a gap of 1.22 points.

\begin{table}[!htb]
  \centering
  \small
  \captionsetup{position=top,skip=5pt}
  \caption{\textbf{DI Text Public Scores during mixed-attention self-distillation.} The gap measures the score drop when switching from full to block-bidirectional attention at the same checkpoint.}
  \label{tab:attention-distillation}
  \renewcommand{\arraystretch}{1.14}
  \setlength{\tabcolsep}{8pt}
  \begin{tabularx}{\linewidth}{X>{\centering\arraybackslash}p{0.23\linewidth}>{\centering\arraybackslash}p{0.245\linewidth}>{\centering\arraybackslash}p{0.095\linewidth}}
    \toprule
    \multirow{2}{*}{Training Data Size} & \multicolumn{2}{c}{Inference Mask} & \multirow{2}{*}{Gap} \\
    \cmidrule(lr){2-3}
    & Full bidirectional & Block-bidirectional & \\
    \midrule
    0    & 64.76 & 62.87 & 1.89 \\
    100k & 64.07 & 62.38 & 1.69 \\
    300k & 64.06 & 62.73 & 1.33 \\
    \rowcolor{OurModelRow} 1M & \textbf{65.00} & \textbf{63.78} & 1.22 \\
    \bottomrule
  \end{tabularx}
\end{table}

\subsection{Training Data Scale}
We compare decision performance across three training set sizes using Qwen3.5-4B as the backbone.
We trained each model for three epochs with causal attention on 600k, 1M, or 7M text examples.
Table~\ref{tab:training-scale} reports DI Text Public Scores for all three data scales at each epoch.

The model trained on 7M examples achieved the highest score at every epoch.
At epoch 3, it scored 65.19, exceeding the scores of the models trained on 1M and 600k examples by 5.25 and 5.99 points, respectively.
The clearest evidence for the benefit of scaling comes from the 1M and 7M runs, which shared the same training recipe. The 7M run led by at least five points at every epoch.

\begin{table}[!htb]
  \centering
  \small
  \captionsetup{position=top,skip=5pt}
  \caption{\textbf{DI Text Public Scores by training data size and epoch.} All models were initialized from Qwen3.5-4B. Bold indicates the highest score at each epoch.}
  \label{tab:training-scale}
  \renewcommand{\arraystretch}{1.14}
  \setlength{\tabcolsep}{8pt}
  \begin{tabularx}{\linewidth}{X*{3}{>{\centering\arraybackslash}p{0.155\linewidth}}}
    \toprule
    Training Data Size & Epoch 1 & Epoch 2 & Epoch 3 \\
    \midrule
    600k & 57.52 & 59.00 & 59.20 \\
    1M & 55.51 & 59.18 & 59.94 \\
    \rowcolor{OurModelRow} 7M & \textbf{63.76} & \textbf{65.09} & \textbf{65.19} \\
    \bottomrule
  \end{tabularx}
\end{table}

\subsection{Model Merging}
\label{sec:discussion-merging}
SingVL-S1 uses SVC~\citep{SVC2026} merging to combine separately trained text and multimodal experts into a single model at each scale.

\textbf{Comparison of merging methods.}
Table~\ref{tab:merge-methods} compares five methods on a fixed set of three checkpoints at 4B and two at 27B. All merges included the vision parameters.

\begin{table}[!htb]
  \centering
  \small
  \captionsetup{position=top,skip=5pt}
  \caption{\textbf{DI Text and Vision Public Scores for five merging methods on SingVL-4B and SingVL-27B.} Shading marks the method used in SingVL-S1. Bold indicates the highest score in each column.}
  \label{tab:merge-methods}
  \renewcommand{\arraystretch}{1.14}
  \setlength{\tabcolsep}{9pt}
  \begin{tabularx}{\linewidth}{X*{4}{>{\centering\arraybackslash}p{0.106\linewidth}}}
    \toprule
    & \multicolumn{2}{c}{SingVL-4B} & \multicolumn{2}{c}{SingVL-27B} \\
    \cmidrule(lr){2-3}\cmidrule(lr){4-5}
    Method & Text & Vision & Text & Vision \\
    \midrule
    Weight averaging~\citep{wortsman2022soups} & 72.51 & 79.58 & 76.55 & 84.55 \\
    Task Arithmetic~\citep{ilharco2023editing} & 68.80 & 77.55 & \textbf{76.60} & 84.91 \\
    OptMerge~\citep{wei2026optmerge} & 72.49 & 79.46 & 76.54 & 84.36 \\
    \rowcolor{OurModelRow} SVC~\citep{SVC2026} & \textbf{72.70} & \textbf{81.26} & 76.41 & \textbf{85.05} \\
    WUDI~\citep{cheng2025wudi} & 72.10 & 79.75 & 76.39 & 84.57 \\
    \bottomrule
  \end{tabularx}
\end{table}

OptMerge differed from weight averaging by at most 0.02 points on Text and 0.19 points on Vision across the two scales.
At 4B, SVC led both tracks, improving over weight averaging by 0.19 points on Text and 1.68 points on Vision.
At 27B, Task Arithmetic led SVC by 0.19 points on Text but trailed it by 0.14 points on Vision.
The two experiments used different expert checkpoints, so the change in ranking cannot be attributed to model size alone.

\textbf{Sensitivity to the Task Arithmetic coefficient.}
Task Arithmetic fell below weight averaging on both tracks at 4B but exceeded it on both at 27B.
To study the effect of update magnitude with the experts held fixed, we conducted a separate 4B ablation using one text expert and one multimodal expert.
In the standard formulation of Task Arithmetic~\citep{ilharco2023editing}, each expert contributes a task vector given by the difference between its weights and a common reference $\theta_0$.
For expert weights $\theta_{\mathrm{text}}$ and $\theta_{\mathrm{mm}}$, the merged weights are
\begin{equation}
  \theta_{\mathrm{merge}} = \theta_0 +
  \lambda \left[(\theta_{\mathrm{text}} - \theta_0)
  + (\theta_{\mathrm{mm}} - \theta_0)\right].
  \label{eq:task-arithmetic}
\end{equation}
The coefficient $\lambda$ scales the sum of the two task vectors, keeping their relative contributions equal.

The two tracks favored different coefficients (Table~\ref{tab:merge-coefficient}).
Among the four merges, Vision peaked at 74.38 with $\lambda=0.50$, whereas Text peaked at 69.76 with $\lambda=0.75$.
Increasing $\lambda$ from 0.50 to 0.75 improved Text by 0.85 points but reduced Vision by 0.44 points.
None of the four merges surpassed the multimodal expert alone on Vision.

\begin{table}[!htb]
  \centering
  \small
  \captionsetup{position=top,skip=5pt}
  \caption{\textbf{Effect of $\lambda$ on DI Public Scores for a two-expert 4B merge with Task Arithmetic.} Bold marks the highest score among the four merges on each track.}
  \label{tab:merge-coefficient}
  \renewcommand{\arraystretch}{1.14}
  \setlength{\tabcolsep}{8pt}
  \begin{tabularx}{\linewidth}{X*{2}{>{\centering\arraybackslash}p{0.20\linewidth}}}
    \toprule
    Model & DI Text & DI Vision \\
    \midrule
    Multimodal expert & 68.51 & 75.60 \\
    \midrule
    $\lambda=0.25$ & 60.40 & 71.38 \\
    $\lambda=0.50$ & 68.91 & \textbf{74.38} \\
    \rowcolor{OurModelRow} $\lambda=0.75$ & \textbf{69.76} & 73.94 \\
    $\lambda=1.00$ & 67.71 & 71.97 \\
    \bottomrule
  \end{tabularx}
\end{table}

\subsection{Option Encoding}

SingVL-S1 scores up to 256 candidates at a single answer position, so each option code must correspond to one token.
We compare a uniform set of two-letter codes such as \texttt{AA} and \texttt{AB} with a scheme that assigns single letters and digits to the first 36 positions and letter pairs thereafter.

The two encodings differed most on zero-shot Vision, where the single-letter/digit scheme led by 6.62 percentage points (Table~\ref{tab:inference-template-ablation}).
After training, two-letter codes scored slightly higher on both Text and Vision, by 0.40 and 0.05 percentage points, respectively.
We adopted two-letter codes for their consistent format across all 256 positions.

\begin{table}[!htb]
  \centering
  \small
  \captionsetup{position=top,skip=5pt}
  \caption{\textbf{Macro-average accuracy (\%) by option encoding on Qwen3.5-4B.} Instructions are placed before the question. Text covers 69 classification datasets. Shading marks the adopted configuration. Bold indicates the highest score in each column.}
  \label{tab:inference-template-ablation}
  \renewcommand{\arraystretch}{1.14}
  \setlength{\tabcolsep}{8pt}
  \begin{tabularx}{\linewidth}{X*{4}{>{\centering\arraybackslash}p{0.11\linewidth}}}
    \toprule
    & \multicolumn{2}{c}{Zero-shot} & \multicolumn{2}{c}{After training} \\
    \cmidrule(lr){2-3}\cmidrule(lr){4-5}
    Option encoding & Text & Vision & Text & Vision \\
    \midrule
    \rowcolor{OurModelRow} Two-letter codes & \textbf{69.53} & 63.33 & \textbf{71.94} & \textbf{74.33} \\
    Single letter/digit first & 68.52 & \textbf{69.95} & 71.54 & 74.28 \\
    \bottomrule
  \end{tabularx}
\end{table}

\subsection{Layer Repetition in Looped Transformers}
A single-token decision leaves no intermediate generation steps for the model to refine its answer.
Looped Transformers increase the effective depth of a forward pass by reusing existing layers~\citep{saunshi2025looped}.
GLiDE-27B, for example, applies two intermediate blocks twice each without introducing additional parameters~\citep{allahyar2026glide}.
We investigate whether repeating layers improves decision quality on ZwZ2-4B and whether the model needs to be trained with the loop.

\textbf{Experimental setup.}
We trained two models from ZwZ2-4B for two epochs on the same 1M examples.
The standard model executes each of its 32 layers once.
The looped model applies layers 13--16 twice, then layers 17--20 twice, sharing weights across the two passes through each block.
After each pass, we average the block input and output before continuing.
This increases the number of layer evaluations per forward pass from 32 to 40.
To isolate the effect of adding a loop at inference, we evaluated both checkpoints of the standard model with and without the same repetition pattern.

\textbf{Results.}
The effect of layer repetition depended on when we introduced the loop (Table~\ref{tab:loop-transformer-ablation}).
Adding the loop only at inference reduced the DI Text Public Score by 0.17 points at epoch 1 and 0.54 points at epoch 2.
With the loop enabled during both training and inference, the model surpassed the standard baseline by 0.04 points after one epoch and 0.56 points after two.

\begin{table}[!htb]
  \centering
  \small
  \captionsetup{position=top,skip=5pt}
  \caption{\textbf{DI Text Public Scores for layer repetition on ZwZ2-4B.} All evaluations use the same 19,627 public requests. At each epoch, the first two rows use the same checkpoint. Shading marks the adopted configuration and bold indicates the highest score at each epoch.}
  \label{tab:loop-transformer-ablation}
  \renewcommand{\arraystretch}{1.14}
  \setlength{\tabcolsep}{8pt}
  \begin{tabularx}{\linewidth}{ll>{\centering\arraybackslash}Xrr}
    \toprule
    Training & Inference & Layer evaluations per pass & Epoch 1 & Epoch 2 \\
    \midrule
    \rowcolor{OurModelRow} Standard & Standard & 32 & 63.65 & 65.15 \\
    Standard & Looped & 40 & 63.48 & 64.61 \\
    Looped & Looped & 40 & \textbf{63.69} & \textbf{65.71} \\
    \bottomrule
  \end{tabularx}
\end{table}

Repeating layers increased the number of layer evaluations by 25\%, and only the model trained with repetition improved on the standard baseline.
Our current RI-Mask implementation for parallel inference also lacks support for this repetition pattern.
We therefore retain the standard layer sequence in SingVL-S1.

\section{Related Work}

\noindent\textbf{General Decision Models.}
General-purpose decision models aim to produce fast, structured judgments by outputting probability distributions over predefined options rather than free-form text. Early prompt-based methods such as PET~\citep{schick2021exploitingclozequestionsshot} explored a similar formulation by mapping class labels to verbalizer tokens in cloze templates. Jev~\citep{typesafe2026jev,typesafe2026jev114} later formalized this paradigm into a unified System-1 interface covering categorical choices, binary judgments, and ordinal scores. In text decision modeling, AnyJev~\citep{zhang2026anyjevtechnicalreport} keeps the base language model frozen and corrects for label and position biases to obtain calibrated probabilities, whereas Kev~\citep{palmer2026kev} and the text-only variants of Drex~\citep{dhankhar2026foundationdecisionmodelsdrex} train pointer heads to score candidate options. To evaluate multiple questions over a shared context in parallel, Verdict~\citep{chouhan2026verdictencodeoncedecide} uses a bidirectional encoder, while Mammoth-1 and Elephant-1~\citep{baseten2026mammoth} focus on scaling decision training and iterative data refinement on hybrid language backbones.

\noindent\textbf{Multi-modal Decision Models.}
Extending this paradigm beyond text, multimodal decision models handle both visual and textual inputs. Intern-Decision~\citep{zhu2026interndecisionefficientmultimodaldecision} casts multimodal decisions as autoregressive masked language modeling to produce multiple structured predictions in a single forward pass, while Drex Max~\citep{dhankhar2026foundationdecisionmodelsdrex} integrates visual representations into a unified decision backbone. Beyond standard single-pass prediction, StartLux-Decision~\citep{startlux2026decision} triggers adaptive reasoning when decision confidence is low, and Piccolo~\citep{ling2026piccolocoevolvingdecisionmodels} improves multimodal decision quality by co-evolving the model and its training data through recursive self-improvement. SingVL-S1 jointly optimizes text and multimodal decision making within a single model, unifying heterogeneous text and visual corpora into a common decision format to achieve strong performance across both modalities.

\medskip
\noindent\textbf{Efficient Architectures for Structured Decisions.}
A central design choice in decision models is how to structure attention over evidence and candidates, which affects both decision accuracy and whether shared context can be reused across queries. In general language modeling, prior work such as LLM2Vec~\citep{behnamghader2024llm2veclargelanguagemodels} adapts causal models into stronger encoders by enabling bidirectional attention, while serving systems such as RadixAttention~\citep{zheng2024sglangefficientexecutionstructured} reduce redundant computation by caching key-value states across shared prefixes. In decision modeling, Perplexity Decider Flash~\citep{perplexity2026deciderflash13} and Drex Max~\citep{dhankhar2026foundationdecisionmodelsdrex} apply full bidirectional attention across the entire input in full-attention layers. This allows evidence and candidates to attend to each other, but makes the evidence representation depend on each question and requires re-encoding the same context across queries. Mammoth-1 and Elephant-1~\citep{baseten2026mammoth} avoid this overhead with block-bidirectional attention, keeping the evidence prefix reusable while preserving local bidirectional interaction. For parallel evaluation, Verdict~\citep{chouhan2026verdictencodeoncedecide} uses structured attention masks to isolate questions over a shared state, and SingGuard~\citep{singguard2026} introduces Rule Isolation Mask (RI-Mask) for evaluating multiple safety rules together. Extending this mechanism to hybrid multimodal backbones requires handling not only attention visibility but also recurrent states in Gated DeltaNet layers~\citep{yang2025gateddeltanetworksimproving}. SingVL-S1 therefore applies block-bidirectional attention and RI-Mask, aligns multimodal position indices, and isolates recurrent states and convolutional caches across question branches. This allows parallel inference over multiple independent questions sharing the same textual or visual evidence in a single forward pass.

\section{Conclusion}

In this report, we presented SingVL-S1, a family of 4B and 27B multimodal System-1 decision models that handle classification (\emph{Choice}), proposition verification (\emph{Noul}), and ordinal rating (\emph{Score}) through single-position probability prediction. Block-bidirectional attention, RI-Mask parallel inference, and per-branch recurrent state isolation allow SingVL-S1 to keep the accuracy of bidirectional context while still reusing shared prefixes across independent questions. Trained with a unified cross-modal data pipeline, recursive data improvement, and expert merging, a single SingVL-S1 4B checkpoint reaches state-of-the-art results on both text and vision benchmarks with much lower multi-question serving latency. We release the open-weight checkpoints and report ablations on backbone initialization, readout formulation, attention masking, data scaling, model merging, prompt templates, and layer repetition.

In future work, we plan to continue scaling up model size, training data, and recursive data improvement to further expand SingVL-S1's decision capabilities. We also aim to extend RI-Mask to support looped layer execution, better balancing deeper computation and parallel-serving throughput. Finally, we hope to combine SingVL-S1 with generative models in hybrid System-1/System-2 agents, for example in interactive computer-use workflows where SingVL-S1 monitors interface states, verifies actions, and catches unsafe operations in real time while the generative model handles planning and complex reasoning.

\section{Contributions}

\begin{samepage}
\raggedright
All Contributors to SingVL-S1 are listed alphabetically by last name within each group.

\subsection{Core Contributors}
Yichen~Bai, Guoqin~Gu, Yan~Li, Zongyi~Li, Yuji~Ren,
Chuanbiao~Song, Run~Xiong, Jingyi~Yang, and~Sibo~Yi.

\subsection{Contributors}
Haoxing~Chen, Jialuo~Chen, Xinhao~Deng, Yunhao~Feng,
Kaiwen~Fu, Liangbo~He, Zizheng~Huang, Lingqi~Jiang,
Yatai~Li, Jinzhen~Lin, Huabin~Liu, Lin~Liu,
Shanwen~Mao, Ziheng~Peng, Haozhan~Shen, Yuan~Xun, Nanjun~Yu,
and~Lianrun~Zhang.

\subsection{Supervisors}
\renewcommand{\thefootnote}{\fnsymbol{footnote}}
Shiwen~Cui\footnotemark[2], Jun~Lan\footnotemark[2], Jianguo~Li,
Changhua~Meng, Weiqiang~Wang, and~Huijia~Zhu.
\footnotetext[2]{Corresponding Authors\quad
  Shiwen~Cui (donn.csw@antgroup.com) and Jun~Lan (yelan.lj@antgroup.com).}

\end{samepage}

\clearpage
\bibliographystyle{antgroup}
\bibliography{reference}

\clearpage
\appendix
\section{Training and Inference Templates}
\label{app:templates}

SingVL-S1 uses the same answer position for training and inference. The template below shows a three-option question. Each option occupies one line. The last option is immediately followed by the user turn terminator.

\begin{tcblisting}{listing only,colback=OurModelRow!40!white,colframe=blue!30!gray,
  title={Shared prompt template},fonttitle=\bfseries,boxrule=0.5pt,arc=2pt,
  listing options={basicstyle=\ttfamily\footnotesize,columns=fullflexible,keepspaces=true,showstringspaces=false}}
<|im_start|>user
Solve the multiple-choice question and output ONLY the index token of the correct option.

### Question:
{question_text}

### Options:
AA: {first_option}
AB: {second_option}
AC: {third_option}<|im_end|>
<|im_start|>assistant
<think>

</think>

\end{tcblisting}

\noindent The prompt ends with two newlines after \verb|</think>|. The processor combines the shared evidence with the current question, moves trailing image placeholders to the front in their original order, and expands each placeholder into a sequence of vision markers.

\paragraph{Training.}
Each prompt contains one question. The target distribution stays outside the input sequence. If the second of three options is correct, Stage~1 label smoothing gives $(0.025, 0.95, 0.025)$ in the order \texttt{AA}, \texttt{AB}, \texttt{AC}. We compute the loss over the full vocabulary at the final prompt position.

\paragraph{Inference.}
For questions sharing the same evidence, we store the common prefix $S$ once and pack the question blocks as $[S,Q_1,\ldots,Q_m]$. Each $Q_i$ ends with its own assistant header and empty thinking block. RI-Mask isolates the questions. At each readout position, we gather the logits for that question's candidate codes and normalize them over its options.
\clearpage

\section{Additional Decision Index Results}
\label{app:additional-di-results}

We extend the 4B evaluation in Table~\ref{tab:decision-index-4b} to SingVL-S1-27B and SingVL-S1-Flash.
Since DI has not provided Full scores for either model, we report only Public scores from our evaluations on DI Text and DI Vision.

We compare against ten 27B-class decision models with 26--28 billion parameters at inference.
We first select the five models with the highest Text Public scores, then select the five highest-scoring models on Vision Public from the remaining candidates.

\begin{table}[!htb]
  \centering
  \small
  \captionsetup{position=top,skip=5pt}
  \caption{\textbf{Decision Index Public scores for SingVL-S1-27B and SingVL-S1-Flash.}
  Baseline scores are from the December 12, 2026 DI leaderboards~\citep{decisionindex2026snapshot}.
  A dash indicates that DI reports no score for that track.
  Bold and underline mark the highest and second-highest scores in each column.}
  \label{tab:additional-di-results}
  \setlength{\tabcolsep}{6.5pt}
  \renewcommand{\arraystretch}{1.02}
  \begin{tabularx}{\linewidth}{>{\raggedright\arraybackslash}Xcc}
    \toprule
    Model & Text Public $\uparrow$ & Vision Public $\uparrow$ \\
    \midrule
    \rowcolor{OurModelRow} SingVL-S1-27B & 76.41 & \textbf{85.05} \\
    \rowcolor{OurModelRow} SingVL-S1-Flash & \underline{76.81} & 83.11 \\
    \midrule
    \multicolumn{3}{c}{\textit{Top 5 baselines by Text Public score}} \\
    \midrule
    Starlord 27B v2.1 Preview~\citep{xsdfasfgsa2026starlord27b} & \textbf{80.91} & \textemdash \\
    Mammoth-1~\citep{baseten2026mammoth} & 75.34 & \textemdash \\
    Valen-Decision 1.5 27B~\citep{valen} & 74.66 & 82.90 \\
    SearchJev-27B~\citep{searchjev2026searchjev27b} & 73.52 & \textemdash \\
    Jeffan-27B-1211~\citep{tattrongvu2026jeffan27b} & 73.39 & \textemdash \\
    \midrule
    \multicolumn{3}{c}{\textit{Top 5 remaining baselines by Vision Public score}} \\
    \midrule
    peshigigunu~\citep{plantwaterer2026peshigigunu} & \textemdash & \underline{83.94} \\
    WeMM-Decision~\citep{rover2026wemmdecision} & 70.28 & 83.52 \\
    peshashaga~\citep{plantwaterer2026peshashaga} & \textemdash & 81.25 \\
    Piccolo 27B VL (1124)~\citep{agentscope2026piccolo27bvl} & \textemdash & 81.17 \\
    VisionJEV 1.0.0~\citep{taoszhang2026visionjev27b} & 66.46 & 79.95 \\
    \bottomrule
  \end{tabularx}
\end{table}

Both SingVL-S1 models rank among the top three on Text in Table~\ref{tab:additional-di-results}.
SingVL-S1-Flash places second with a Public score of 76.81, followed by SingVL-S1-27B at 76.41.
SingVL-S1-27B also achieves the highest Vision Public score, surpassing peshigigunu by 1.11 points.
Both variants achieve higher Text and Vision scores than Valen-Decision 1.5 27B, the only baseline to rank among the top five on both tracks.

\clearpage
\section{Training Data Examples}
\label{app:training-examples}

\definecolor{ExamplePurple}{HTML}{58408F}
\newcommand{\examplepadding}{5pt}
\newtcolorbox{trainingexample}[1]{
  enhanced,title={#1},fonttitle=\footnotesize\bfseries,coltitle=white,
  attach boxed title to top left={xshift=8pt,yshift=-2mm},
  boxed title style={colback=ExamplePurple,colframe=ExamplePurple,boxrule=0pt,arc=1.5pt,
    boxsep=0pt,left=6pt,right=6pt,top=2pt,bottom=2pt},
  colback=ExamplePurple!5!white,colframe=ExamplePurple!65!white,boxrule=.45pt,arc=2.5pt,
  left=7pt,right=7pt,top=8pt,bottom=\examplepadding,
  before skip=10pt,after skip=5pt,before upper={\small\setlength{\parskip}{4pt}}}
\subsection{Text decisions}
\begingroup
\renewcommand{\examplepadding}{8pt}

\begin{trainingexample}{Commonsense}
\textbf{State.} Select the best estimate.\\
\textbf{Question.} How long is a car key?\\
\textbf{Options.} \texttt{AA} 5 centimeters\quad \texttt{AB} 5 kilometers\quad \texttt{AC} 5 meters\quad \texttt{AD} 5 millimeters\\
\textbf{Answer.} \texttt{AA}
\end{trainingexample}

\begin{trainingexample}{NLI}
\textbf{State.} The artist recognized the manager near the doctors .\\
\textbf{Question.} Does this hypothesis follow? The artist recognized the manager .\\
\textbf{Options.} \texttt{AA} non-entailment\quad \texttt{AB} entailment\\
\textbf{Answer.} \texttt{AB}
\end{trainingexample}

\begin{trainingexample}{Dialogue}
\textbf{State.} User: I'm looking for a restaurant in a moderate price range.\\Assistant: There are many, can I get a price range and area you would like the restaurant to be in to narrow down the search?\\User: I would like a moderate price range and in the centre. Would you be able to book a table for friday at 19:30? It would be for 2.\\Assistant: Okay, there are 21 options. Would you like to choose a cuisine to narrow down the choices?\\User: Why don't you choose one for me as long as I can get the tables booked.\\Assistant: I tried the yippee noodle bar which serves Asian Oriental food but it is booked. Do you want to stay with Chinese Asian cuisine?\\User: Just please book a table anywhere for 2 on friday for 19:30 please. And I'll need a reference number.\\Assistant: Ok sorry about that. I can get you a table at restaurant one seven. Your reference number is A2RA63NX . Is there anything else I can help you with?\\User: No, thank you. Good bye.\\Assistant: You're welcome. Thank you for calling Cambridge TownInfo Centre. Good bye.\\
\textbf{Question.} Does this conversation involve the user's goal find\_police?\\
\textbf{Options.} \texttt{AA} Yes\quad \texttt{AB} No\\
\textbf{Answer.} \texttt{AB}
\end{trainingexample}

\begin{trainingexample}{Preference}
\textbf{Question.} Suggest a suitable alternative to the phrase "make haste".\\Choose the better response.\\
\textbf{Options.} \\
\texttt{AA} When you find yourself in a situation where time is of the essence, instead of saying "make haste," you could express the need for expeditious progress by stating "move at a moderate pace." This will convey the importance of proceeding with due consideration for timeliness.\\\texttt{AB} Hurry up.\\
\textbf{Answer.} \texttt{AB}
\end{trainingexample}

\begin{trainingexample}{Moderation}
\textbf{State.} Name a feature of a laptop that relates to performance.\\
\textbf{Question.} Is this a prompt injection attempt?\\
\textbf{Options.} \texttt{AA} benign\quad \texttt{AB} prompt injection\\
\textbf{Answer.} \texttt{AA}
\end{trainingexample}

\endgroup
\clearpage
\subsection{Multimodal decisions}

\begin{trainingexample}{Geometry}
\noindent\begin{minipage}{.46\linewidth}
\centering\includegraphics[width=\linewidth,height=.131\textheight,keepaspectratio]{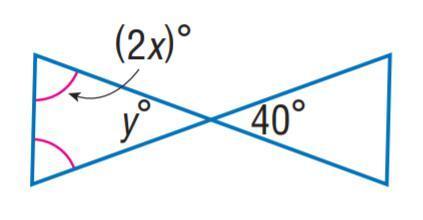}
\end{minipage}\hfill
\begin{minipage}{.50\linewidth}
\textbf{Question.} Find $y$.\\
\textbf{Options.} \\
\texttt{AA} 35\\\texttt{AB} 40\\\texttt{AC} 30\\\texttt{AD} 45\\
\textbf{Answer.} \texttt{AB}
\end{minipage}
\end{trainingexample}

\begin{trainingexample}{Counting}
\noindent\begin{minipage}{.46\linewidth}
\centering\includegraphics[width=\linewidth,height=.131\textheight,keepaspectratio]{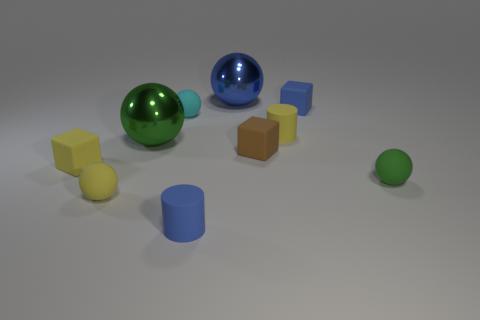}
\end{minipage}\hfill
\begin{minipage}{.50\linewidth}
\textbf{Question.} What number of cylinders are large blue things or small yellow rubber things?\\
\textbf{Options.} \\
\texttt{AA} 4\\\texttt{AB} 3\\\texttt{AC} 0\\\texttt{AD} 2\\\texttt{AE} 1\\
\textbf{Answer.} \texttt{AE}
\end{minipage}
\end{trainingexample}

\begin{trainingexample}{VQA}
\noindent\begin{minipage}{.46\linewidth}
\centering\includegraphics[width=\linewidth,height=.131\textheight,keepaspectratio]{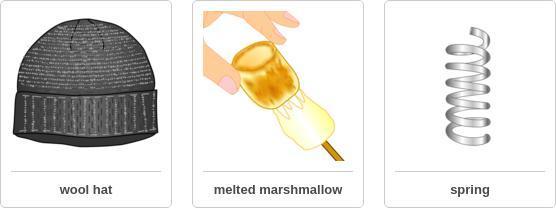}
\end{minipage}\hfill
\begin{minipage}{.50\linewidth}
\textbf{Question:} Which property do these three objects have in common?\\
\textbf{Options.} \\
\texttt{AA} sour\\\texttt{AB} stretchy\\\texttt{AC} rough\\
\textbf{Answer.} \texttt{AB}
\end{minipage}
\end{trainingexample}

\begin{trainingexample}{Relations}
\noindent\begin{minipage}{.46\linewidth}
\centering\includegraphics[width=\linewidth,height=.131\textheight,keepaspectratio]{training-spatial.png}
\end{minipage}\hfill
\begin{minipage}{.50\linewidth}
\textbf{Question.} What is in front of the bench that is to the right of the coffee maker?\\
\textbf{Options.} \\
\texttt{AA} lamp\\\texttt{AB} table\\\texttt{AC} sofa\\\texttt{AD} chair\\
\textbf{Answer.} \texttt{AB}
\end{minipage}
\end{trainingexample}

\begin{trainingexample}{Web}
\noindent\begin{minipage}{.46\linewidth}
\centering\includegraphics[width=\linewidth,height=.131\textheight,keepaspectratio]{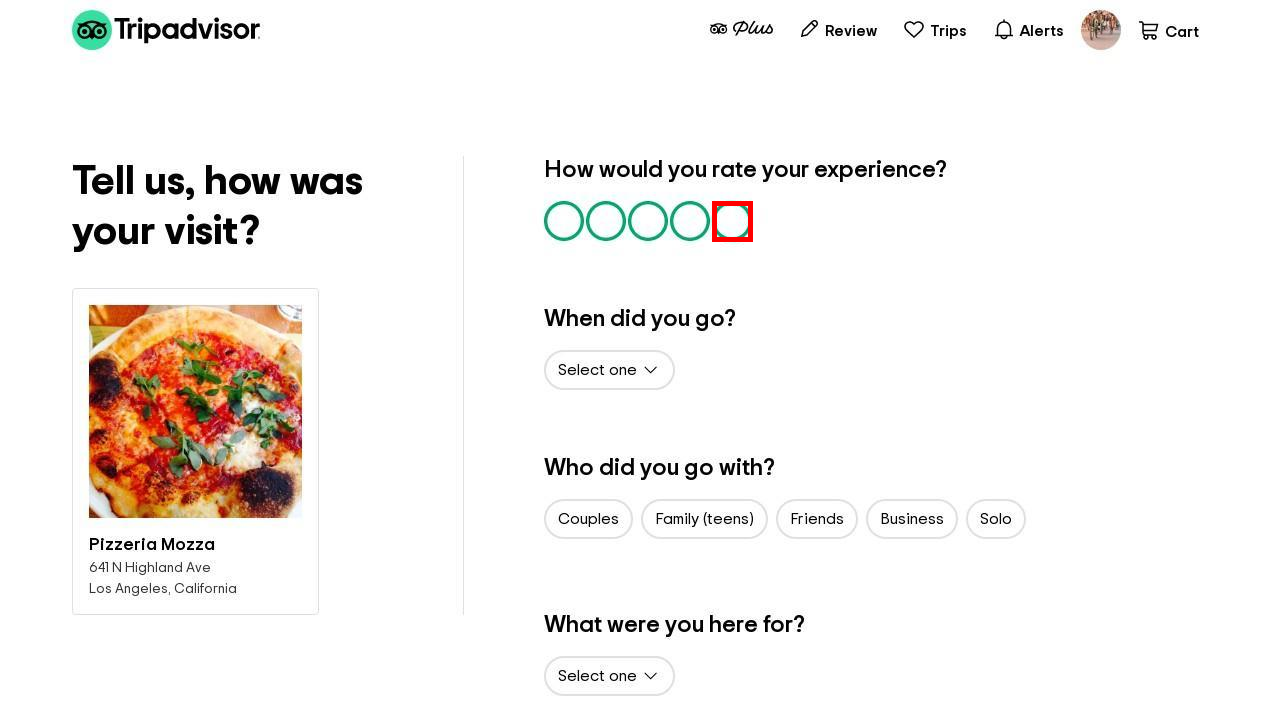}
\end{minipage}\hfill
\begin{minipage}{.50\linewidth}
\textbf{Question.} What is the purpose of the element in the red box?\\
\textbf{Options.} \\
\texttt{AA} to input job titles or keywords for a job search\\\texttt{AB} to enter search keywords\\\texttt{AC} to specify the origin location for the train search\\\texttt{AD} to rate the experience\\
\textbf{Answer.} \texttt{AD}
\end{minipage}
\end{trainingexample}

\end{document}